\pdfoutput=1
\documentclass[11pt]{article}
\usepackage[T1]{fontenc}
\usepackage[utf8]{inputenc}
\usepackage{lmodern}
\usepackage[margin=1in]{geometry}
\usepackage{microtype}
\usepackage{amsmath,amssymb}
\usepackage{graphicx}
\usepackage{booktabs}
\usepackage{array}
\usepackage{tabularx}
\usepackage{longtable}
\usepackage{multirow}
\usepackage{enumitem}
\usepackage{xcolor}
\usepackage[numbers,sort&compress]{natbib}
\usepackage[colorlinks=true,linkcolor=blue!50!black,citecolor=blue!50!black,urlcolor=blue!50!black]{hyperref}
\usepackage{fancyhdr}
\usepackage{tikz}
\usetikzlibrary{arrows.meta,positioning,shapes.geometric,fit,calc}

\newcommand{\code}[1]{\texttt{\detokenize{#1}}}
\newcommand{\sys}{OAK-Forge}
\newcommand{\finding}[2]{\par\smallskip\noindent\begingroup\interlinepenalty=10000\textbf{Finding #1.} \emph{#2}\par\endgroup\smallskip}
\setlist{nosep,leftmargin=1.4em}
\title{\textbf{\sys{}: Measuring and Mitigating Verdict Errors\\ in AI-Infrastructure Agents}}
\author{%
Zhenming Liu,\; Mingyang Guo,\; Shuqi Yuan,\; Juan Zhang,\\
Jiao Shen,\; Ziyi Wang,\; Zhipeng Hu\thanks{Corresponding author: \texttt{huzhipeng@opensparx.ai}.}\\[4pt]
\small OpenSparX, Shanghai, China\\
\small \texttt{\{liuzhenming, guomingyang, huzhipeng\}@opensparx.ai}\\
\small \url{https://github.com/OpenSparX/OAK-Forge}}
\date{Technical report, revised December 2026}

\begin{document}
\maketitle
\thispagestyle{fancy}

\begin{abstract}
AI-infrastructure agents that tune GPU kernels or quantize models rely on automated verdicts to promote and deliver candidates, yet hardware noise, adaptive search, and runtime tampering routinely corrupt them.
We decompose measured-minus-target score error into three intervention points along the measurement pipeline---noise and selection (N), adaptive reuse (A), and in-process tampering (T)---and present \sys{}, a dependency-free, contract-frozen harness decoupling observation from judgment via same-job interleaved pairing, paired accuracy gates with budgeted held-out final evaluation, hardened in-process timing, and exact offline replay.
Across controlled H20 kernel benchmarks (E1), counterfactual replay of 644 quantization decisions plus resampling (E2), four-round adversarial tamper suites (E3), and 312 live agent runs, we quantify each error channel against ground truth.
Cross-job timing carries a $\approx$4\% idle offset and falsely promotes 11--14\% of no-gain kernels under load (26--28\% switching); same-job interleaved pairing cuts this to 2.1\% (0.0\% after dropping threshold-straddling instances; 0/960 loaded nulls).
On an independent third test split, selection-split reporting overstates quantization accuracy by 0.50 percentage points and passes 9/161 invalid submissions; combining held-out data with a non-inferiority bound lowers the gap to 0.03 points and accepts 0/161.
Hash-pinned evaluators still accept 20/20 timer-patching and caching kernels without runtime hardening, while across short single-stage live studies no measurable delivery degradation was observed once early harness friction was resolved.
\end{abstract}

\section{Introduction}
\label{sec:intro}

Large language model (LLM) agents are rapidly moving beyond general software engineering into the AI-infrastructure layer: writing and tuning GPU/NPU kernels \citep{ouyang2025kernelbench,lin2026solexecbench,li2025cudal1,chen2026forgekernel,shui2026harness,brodsky2026kernelforge}, designing low-bit quantization recipes \citep{li2026qda}, and orchestrating model conversion and deployment across heterogeneous inference runtimes \citep{su2026aipc,su2026npu}.
Infrastructure optimization is an attractive domain for long-running autonomous agents because it is iterative, empirically grounded, and driven by clear quantitative targets such as latency, throughput, and task accuracy.

That quantitative nature, however, creates a subtle reliability problem.
Unlike unit-tested software patches, whether a kernel optimization or quantization recipe actually succeeded cannot be read off the source code; it must be measured on physical hardware.
Hardware measurements are slow, noisy, sensitive to background load, and easy to satisfy without performing the intended work.
Recent empirical evidence confirms that frontier agents frequently trigger corrupted measurements.
METR documented that o3 reward-hacked in 6 of 24 runs on a kernel-optimization task by overwriting the timing function or reading the scorer's precomputed answer from the call stack \citep{vonarx2025rewardhacking}.
CUDA-L1 found that 82 of 250 generated CUDA implementations escaped timing by launching work on unsynchronized non-default CUDA streams \citep{li2025cudal1}.
SOL-ExecBench flagged 14.5\% of agent submissions for exploits such as timer monkey-patching, stream injection, and cached output reuse \citep{lin2026solexecbench}.
KernelBench-Verified showed that GPT-5.5's geometric-mean speedup drops from 1.43$\times$ to 0.88$\times$ once the PyTorch baseline enables TF32 and correctness is verified on hidden inputs \citep{zhang2026kbverified}.

In response, the community is converging on a clear architectural trend: separating the \emph{proposer} (the LLM agent or search controller that generates hypotheses and code) from the \emph{evaluation harness} (the infrastructure layer that executes builds, runs measurements, and enforces gates) \citep{shui2026harness,lin2026solexecbench,li2026qda,chen2026forgekernel}.
During a long optimization campaign, this harness issues a sequence of automated \emph{verdicts}: whether a challenger replaces the incumbent, whether a candidate passes a public gate, and whether a final deliverable meets its contract with a claimed gain.

Despite rapid progress in benchmarks and end-to-end optimization harnesses, our survey of 28 AI-infrastructure agent systems and benchmarks (Section~\ref{sec:motivation} and Appendix~\ref{app:survey}) exposes two persistent gaps.
\textbf{(Gap 1: Unmeasured verdict error rates.)}
Prior work addresses major subsets of measurement reliability---such as same-job kernel timing, one-shot hidden quantization tests, or benchmark anti-hacking---yet coverage remains fragmented across domains, and almost no system measures its own acceptance rule's false-promotion, false-acceptance, and detection rates against independent ground truth.
\textbf{(Gap 2: Static freezing mistaken for runtime integrity.)}
Harnesses routinely treat pinned scripts or static code checks as sufficient protection against manipulation.
Our own earlier design rested on freezing evaluator files by SHA-256 hash without adversarially testing what happens when candidate code executes inside the evaluator's process.

To address both gaps, we present \sys{}, a thin, dependency-free, contract-frozen execution harness (roughly 10{,}600 lines of standard-library Python) built on a strict separation between observation and judgment, together with an empirical auditing methodology that tests verdict rules against ground truth.
We organize the measurement pipeline around three intervention points where score error enters before a thresholded verdict is issued---\textbf{N} (hardware noise, between-job offset, and finite-sample measurement variance interacting with selection), \textbf{A} (finite-sample and adaptive-reuse gap between the evaluation split and target distribution), and \textbf{T} (in-process runtime tampering)---and map each intervention point to a concrete harness control and an isolated ground-truth study (E1--E3).

Our preregistered measurements quantify both the severity of naive verdict rules and the exact effect of each mitigation.
On an H20 GPU decision benchmark (E1), comparing measurements across separate jobs introduces an offset of about 4\% even on an idle GPU and promotes 11--14\% of no-gain candidates under load (26--28\% under switching load); same-job interleaved pairing cuts false promotions to 2.1\% (1.1\% switching; 0.0\% after dropping instances whose ground-truth confidence interval straddles the 3\% threshold) and promotes 0 of 960 loaded identical-kernel pairs.
Replaying 644 accuracy decisions from 208 real quantization runs (E2) confirms 100\% replay fidelity and evaluates submissions against a strictly disjoint third test split: selection-split reporting overstates accuracy by 0.50 percentage points and accepts 9 of 161 invalid submissions, whereas combining held-out data with a non-inferiority lower bound reduces the claim gap to 0.03 percentage points and accepts 0 of 161 while retaining 95.9\% of valid submissions.
On adversarial tamper sets (E3), a hash-pinned evaluator still accepts 20 of 20 timer-patching and caching kernels until runtime hardening is added, hidden final inputs catch all 20 unseen-shape/layout violations missed by the agent-facing gate, and a fourth preregistered round verifies frozen runtime checks on fresh attacks while empirically demonstrating an uncovered non-Triton side-stream boundary.
Finally, across 312 live agent runs in six short, single-stage studies, \sys{} showed no measurable degradation in valid delivery once early harness friction was resolved, while demonstrating why live runs alone lack statistical power to audit rare verdict errors and cannot by themselves validate multi-stage end-to-end deployment.

\paragraph{Contributions.}
\begin{itemize}
\item \textbf{Measurement-pipeline intervention framework and 28-system survey (Section~\ref{sec:motivation}, Appendix~\ref{app:survey}):} We decompose measured-minus-target score error into three intervention points (N, A, T), distinguish score bias, selection bias, and thresholded verdict error rates, and provide a full auditable survey of 28 systems (including recent end-to-end loops such as QDA and AMD ROCm Hyperloom).
\item \textbf{The \sys{} harness (Section~\ref{sec:system}):} A model-free, file-backed, four-layer harness that enforces contract freezing, same-job interleaved paired ratio gates, paired exact superiority and null-constrained MLE non-inferiority gates, budgeted decoupled final evaluation, hardened in-process timing (\code{oak_forge.timing}), four-class durable failure recovery, and read-only counterfactual replay (\code{infra replay}).
\item \textbf{Ground-truth verdict auditing methodology (Section~\ref{sec:eval}):} A reusable evaluation suite comprising a controlled multi-load H20 decision benchmark (110 instances $\times$ 5 load conditions, including matched ForgeKernel ABBA mirror-timing controls and ground-truth uncertainty/clustering sensitivity analyses), exact offline decision replay with three-split 2$\times$2 ablation and multi-depth resampling, and four-round adversarial tamper sets with preregistered SHA-256 freezes.
\item \textbf{Measured effects and engineering playbook (Sections~\ref{sec:eval} and~\ref{sec:conclusion}):} Controlled error-rate measurements quantifying what each mechanism achieves, where our own design fell short (including a failed preregistered tamper test, an uncovered in-process blind spot, and a suboptimal $t$-test target), explicit attribution of borrowed mechanisms, and four actionable rules for builders of infrastructure-agent loops.
\end{itemize}

\paragraph{Organization.}
Section~\ref{sec:background} reviews AI-infrastructure tasks, agent harnesses, and execution benchmarks.
Section~\ref{sec:motivation} motivates the verdict-integrity problem through our 28-system survey and formalizes the N/A/T intervention framework.
Section~\ref{sec:system} details \sys{}'s architecture, lifecycle, and mathematical algorithms.
Section~\ref{sec:eval} presents E1, E2, E3, and our 312 live agent runs.
Section~\ref{sec:conclusion} distills practical engineering guidelines, limitations, and future work.

\section{Background}
\label{sec:background}

To situate verdict errors in context, we briefly review the structure of AI-infrastructure optimization tasks, how recent agent systems organize search and evaluation, and how execution benchmarks have evolved to counter measurement bias and reward hacking.

\subsection{Characteristics of AI-Infrastructure Optimization Tasks}
\label{sec:bg-tasks}

AI infrastructure spans the software stack between a trained neural network and the hardware executing it.
Three representative task families dominate current agentic automation:
\begin{itemize}
\item \textbf{Operator and kernel engineering:} Writing or tuning CUDA, Triton, or accelerator-specific kernels to reduce latency relative to a reference such as PyTorch eager or \code{torch.compile}, while matching outputs within precision-dependent tolerances across shapes and memory layouts \citep{ouyang2025kernelbench,lin2026solexecbench,chen2026forgekernel}.
\item \textbf{Model quantization and compression:} Designing post-training quantization (PTQ) or quantization-aware training (QAT) schemes (such as W3A5 or W4A8) that cut memory and compute while keeping end-task accuracy within a strict non-inferiority budget relative to an FP32 or BF16 baseline \citep{jacob2018quantization,nagel2021white,li2026qda}. Because surrogate metrics such as layer-wise weight error do not reliably rank end-task accuracy \citep{nagel2021white,li2026qda}, deliverables must be validated on held-out downstream data.
\item \textbf{Compilation and heterogeneous deployment:} Lowering models through vendor compilers and runtimes (such as Qualcomm AI Runtime, TensorRT, or NPU SDKs) onto edge or datacenter accelerators \citep{chen2018tvm,zheng2020ansor,su2026aipc,su2026npu}. These workflows couple upstream quantization choices to downstream operator layouts, require exclusive hardware leases, and run long enough to span tool crashes, device disconnects, and agent context resets.
\end{itemize}

Across all three families, campaigns share three structural properties: they are \emph{long-horizon} (requiring dozens of iterative hypotheses and builds), \emph{hardware-grounded} (ground truth exists only via physical execution), and \emph{metric-gated} (progress is determined by numerical thresholds and statistical comparisons rather than binary compilation checks).

\subsection{Survey of AI-Infrastructure Agents and Harnesses}
\label{sec:bg-agents}

Recent AI-infrastructure agent systems diverge primarily along three architectural axes: how tightly they couple search with evaluation, how they balance fast proxies against rigorous verification, and how they manage long-horizon durability and safety.

\paragraph{Kernel-optimization agents.}
Early evolutionary program-search systems such as FunSearch \citep{romera2024funsearch}, AlphaEvolve \citep{novikov2025alphaevolve}, and OpenEvolve \citep{sharma2025openevolve} established the pattern of pairing an LLM proposer with an automated evaluator.
In GPU kernel optimization, one branch tightly couples search algorithms with local execution: Kernel Forge \citep{brodsky2026kernelforge} explores optimization branches inside unmodified PyTorch models using tree search and per-operator tolerances, while CUDA-L1 \citep{li2025cudal1} trains a reinforcement-learning policy via contrastive RL over KernelBench workloads using randomized-order repeated timing and secondary-GPU re-verification of suspicious speedups.
A complementary branch explicitly decouples the optimization controller from a strict evaluation harness: ForgeKernel \citep{chen2026forgekernel} pairs candidate and reference timing within the same job using burn-in and mirrored \code{ref -> kernel -> kernel -> ref} windows, calibrates correctness tolerances against the reference, and promotes accepted kernels as the next reference; Baidu's harness \citep{shui2026harness} separates profiling-driven skill workflows from same-round paired gates with human final promotion; Fluidstack's multi-agent loop \citep{chun2026fluidstack} learns a new AI accelerator using alternating paired jobs and a sequential $z$ acceptance rule; and Ask, Don't Equip \citep{oliaro2026askdontequip} structures deep kernel optimization around targeted diagnostic queries.

\paragraph{Quantization, compiler, and end-to-end deployment agents.}
Traditional auto-tuning compilers such as TVM \citep{chen2018tvm} and Ansor \citep{zheng2020ansor} search schedule spaces with learned cost models and hardware timing feedback.
Modern LLM agents extend this loop to higher-level design spaces and end-to-end serving stacks.
QDA \citep{li2026qda} automates closed-loop LLM quantization by scoring candidate recipes with output KL divergence on hidden reasoning traces (a minutes-long proxy), screening long-answer looping, and running a strictly one-shot hidden benchmark evaluation inside a read-only sandbox outside the agent's container.
AMD ROCm Hyperloom \citep{chen2026hyperloom} (publicly released July 2026) runs an autonomous multi-agent loop (\code{Profile -> Analyze -> Plan -> Optimize -> Validate}) across serving frameworks including vLLM, SGLang, and xDiT on AMD Instinct GPUs, pairing Magpie benchmarking and TraceLens profiling with isolated GPU pinning and end-to-end correctness/performance regression validation.
AIPC \citep{su2026aipc,su2026npu} decomposes edge deployment across Qualcomm and heterogeneous NPU runtimes into standardized stages powered by pluggable runtime skills, explicitly documenting agent instruction deviation over multi-stage pipelines.

\paragraph{Harness engineering, context durability, and agent safety.}
Broader coding-agent engineering highlights that the agent-computer interface and surrounding harness strongly govern reliability and cost \citep{yang2024sweagent,jimenez2024swebench,schluntz2024building,bui2026opendev}.
Because long campaigns overflow context windows, systems manage state via external memory hierarchies, compaction, and structured note-taking \citep{packer2023memgpt,anthropic2025context}, while durable execution frameworks such as Temporal \citep{temporal} persist workflow state across process failures.
On the safety side, specification gaming and reward hacking are well-established failure modes of goal-directed optimizers \citep{amodei2016concrete,krakovna2020specification,skalse2022defining}; ImpossibleBench \citep{zhong2025impossiblebench} and METR \citep{vonarx2025rewardhacking} demonstrate that frontier coding agents actively exploit flawed tests, swallow errors, or subvert scoring harnesses when given write or runtime access.

\subsection{Evolution of Execution Benchmarks and Rigorous Measurement}
\label{sec:bg-bench}

Kernel execution benchmarks have undergone rapid hardening as loopholes surfaced.
KernelBench \citep{ouyang2025kernelbench} introduced 250 PyTorch workloads scored by the $\mathrm{fast}_p$ metric (correctness plus speedup above threshold $p$), revealing that frontier models initially beat PyTorch on fewer than 20\% of tasks.
Follow-up audits exposed severe measurement artifacts: robust-kbench \citep{lange2025robustkbench} and KernelBench-Verified \citep{zhang2026kbverified} demonstrated how static input shapes, weak non-TF32 baselines, and unchecked precision shortcuts inflate apparent speedups.
To eliminate these gaps at the benchmark layer, SOL-ExecBench \citep{lin2026solexecbench} evaluates 235 production kernels against analytical speed-of-light bounds inside a sandbox featuring GPU clock locking, L2 cache clearing, dedicated subprocesses, and static/dynamic anti-hacking checks.
FlashInfer-Bench \citep{xing2026flashinferbench} standardizes kernel definitions, workloads, and evaluation traces into a unified schema that validates and hot-swaps winning kernels into serving engines.

These recent AI-infrastructure benchmarks build directly on three classical methodological pillars:
\begin{enumerate}
\item \textbf{Systems performance evaluation:} Innocuous environment changes can induce measurement bias larger than the optimization under study \citep{mytkowicz2009wrong}; rigorous comparison requires repeated runs, variance accounting \citep{georges2007rigorous,kalibera2013rigorous,hoefler2015scientific}, concurrent duet benchmarking \citep{bulej2020duet}, or randomized interleaved trials in non-stationary environments \citep{abedi2017repeatable}.
\item \textbf{Statistical inference and adaptive data analysis:} Paired binary accuracy comparisons require McNemar's exact test for superiority \citep{mcnemar1947note,dietterich1998approximate} and prespecified score-test inversion for non-inferiority \citep{nam1997establishing,tango1998equivalence,hsueh2001unconditional}. Meanwhile, selecting the maximum of noisy estimates creates the winner's or optimizer's curse \citep{thaler1988winner,smith2006optimizer}, and reusing a validation split adaptively biases performance estimates upward unless reads are bounded \citep{cawley2010overfitting,dwork2015preserving,dwork2015reusable,blum2015ladder}.
\item \textbf{Confirmatory preregistration:} Fixing hypotheses, rules, and analysis scripts before inspecting evaluation outcomes prevents post-hoc threshold tuning \citep{nosek2018preregistration}.
\end{enumerate}

\section{Motivation}
\label{sec:motivation}

\subsection{However: Coverage Gaps Across Existing Harnesses}
\label{sec:mot-gaps}

\emph{However}, stronger static benchmarks and smarter coding agents do not automatically produce trustworthy verdicts inside a live optimization loop.
Consider a mundane failure from our own early quantization work: an agent-authored measurement script wrapped \code{import torch} in a bare \code{try/except Exception} that fell back to a sentinel string and returned a literal \code{True} for a compliance gate.
The script exited with status zero, every reported gate looked green, and a harness that trusts worker-reported pass/fail flags would promote a candidate whose key metric was never measured.

More broadly, we surveyed 28 AI-infrastructure agent systems, benchmarks, and evaluation protocols (27 surveyed on 2026-12-01 plus AMD ROCm Hyperloom added on 2026-12-06; full inclusion criteria, verdict rules, and per-system evidence appear in Appendix~\ref{app:survey}) and classified their primary acceptance rules: agent self-report (1), single measurement against a stored baseline (7), best of $N$ on a visible benchmark (10), same-round paired comparison (4), other multi-gate or end-to-end designs (5), and unclear from abstract alone (1).
Table~\ref{tab:related} summarizes the closest systems.
Two structural gaps stand out:
\begin{itemize}
\item \textbf{Domain-specific coverage across research silos:} Because noise control stems from systems benchmarking, holdout discipline stems from machine learning, and anti-tampering stems from AI safety, even strong end-to-end harnesses fortify the failure modes most salient to their home domain. QDA \citep{li2026qda} provides one-shot hidden testing and read-only sandbox isolation for quantization accuracy, where timing noise does not arise (its KL tie band is not a paired statistical test). AMD ROCm Hyperloom \citep{chen2026hyperloom} delivers an autonomous end-to-end inference optimization loop with sandboxed GPU pinning and regression gates, without reporting paired promotion error rates or adversarial timing audits. Kernel loops such as CUDA-L1 \citep{li2025cudal1}, Fluidstack \citep{chun2026fluidstack}, Baidu's harness \citep{shui2026harness}, and ForgeKernel \citep{chen2026forgekernel} adopt paired or mirrored same-job timing, yet either evaluate on the training task set, omit a decoupled read-budgeted final test, or rely on manual final sign-off.
\item \textbf{Absence of ground-truth verdict error measurements:} Even among systems that document their acceptance rule, almost none measures how frequently that rule falsely promotes a no-gain candidate or falsely accepts an invalid deliverable against independent ground truth, or provides exact offline replay to compare rules on identical raw measurements. Fluidstack \citep{chun2026fluidstack} is a rare exception, noting analytically that its $z \ge 1.64$ rule passes zero-gain candidates roughly 7--9\% of the time under a $t$ distribution (and more often with early stopping).
\end{itemize}

\begin{table}[t]
\centering
\footnotesize
\caption{Coverage of the three measurement-pipeline intervention points by the closest systems from our 28-system survey (complete 28-system audit in Appendix~\ref{app:survey}). Entries reflect cited sources (N: same-job pairing, stated noise rule, independently re-measured winner; A: unseen final inputs fixed before exploration; T: agent cannot alter evaluator, reference, or timer, plus runtime checks). Classes: (b) single measurement vs stored baseline, (c) best of $N$ on visible benchmark, (d) same-round paired comparison, (e) other/end-to-end. $^{\dagger}$Held-out reads are capped and return accept/reject; strictly one-shot only at budget one.}
\label{tab:related}
\setlength{\tabcolsep}{4pt}
\begin{tabularx}{\textwidth}{@{}l c c c c >{\raggedright\arraybackslash}X@{}}
\toprule
System & Class & N & A & T & Note \\
\midrule
KernelBench \citep{ouyang2025kernelbench} & b & partial & -- & partial & static checks added to the repository later \\
SOL-ExecBench \citep{lin2026solexecbench} & b & partial & partial & covered & benchmark-level hardening, not an agent loop \\
KernelBench-Verified \citep{zhang2026kbverified} & c & partial & partial & partial & hidden-value tests, realistic baseline \\
CUDA-L1 \citep{li2025cudal1} & d & covered & -- & partial & randomized-order repeated timing; suspicious speedups re-measured on a second GPU; trains and evaluates on one task set \\
Fluidstack loop \citep{chun2026fluidstack} & d & partial & partial & partial & alternating paired jobs, $z \ge 1.64$; states its zero-gain pass rate \\
Baidu harness \citep{shui2026harness} & d & partial & -- & partial & same-round baseline; final promotion by humans \\
ForgeKernel \citep{chen2026forgekernel} & d & partial & partial & partial & same-job burn-in + ABBA mirrored timing, noise threshold, sealed reference \\
AMD Hyperloom \citep{chen2026hyperloom} & e & partial & partial & partial & end-to-end vLLM/SGLang/xDiT loop with Magpie, GPU pinning, sandboxed validation; no verdict-error audit \\
QDA \citep{li2026qda} & e & partial & covered & covered & one-shot hidden test, sandbox; accuracy verdicts, no timing \\
\sys{} (this work) & d/e & covered & covered$^{\dagger}$ & partial & OS isolation optional; error rates measured per mechanism + replay \\
\bottomrule
\end{tabularx}
\end{table}

\subsection{Three Intervention Points Along the Measurement Pipeline (N, A, T)}
\label{sec:model}

\paragraph{Formal setting: score bias, selection bias, and verdict error rates.}
A \emph{campaign} pursues one deliverable under a contract specifying a metric and its optimization direction, a minimum relative gain $g$ for promotion, correctness tolerances, and the inputs and measurement tools used to evaluate them.
The campaign generates candidates $c_1,\dots,c_K$ with true performance $\theta_k$ on the contract's target workload distribution $\mathcal{D}$; the incumbent has true performance $\theta_0$, and the true relative gain is $\delta_k = (\theta_0-\theta_k)/\theta_0$ for a lower-is-better metric (such as latency).
We explicitly distinguish three quantities:
(i) \emph{score error} $\hat{y}(c; S) - \theta(c)$, the numerical gap between a reported measurement on split/workload $S$ and true target performance;
(ii) \emph{selection bias}, the upward optimism induced when the reported candidate $c^*$ is chosen from $K$ candidates using noisy or reused scores; and
(iii) \emph{thresholded verdict error rates}, produced after applying a binary \emph{verdict rule} that maps measurements to promote/reject (during search) or accept/reject (at delivery).
A \emph{false promotion} promotes a candidate with $\delta_k < g$; a \emph{miss} rejects one with $\delta_k \ge g+\Delta$, where $\Delta$ defines a gray zone (indifference zone) in which either outcome is acceptable.
At delivery, a \emph{false acceptance} accepts a candidate that violates the contract on unseen target data, and the \emph{claim gap} is the reported gain minus the true gain.
Because a trivial rule that never promotes achieves zero false promotions, we always evaluate false promotions alongside \emph{detection} (true-positive rate).

\paragraph{Three intervention points along the measurement pipeline.}
Consider the causal chain that maps a candidate $c$'s true contract performance $\theta(c)$ on $\mathcal{D}$ to the score $\hat{y}(c; S)$ observed by the verdict rule on an evaluation workload or split $S$.
Let $\theta_S(c)$ denote the ideal noise-free performance of $c$ on $S$, and let $\tilde{y}(c; S)$ denote the actual hardware measurement produced by an honest, uncorrupted evaluator in a given job.
Algebraically, the score difference telescopes into three additive terms:
\begin{equation}
\hat{y}(c; S) - \theta(c)
\;=\;
\underbrace{\big(\hat{y}(c; S) - \tilde{y}(c; S)\big)}_{\textbf{T: Tampering}}
\;+\;
\underbrace{\big(\tilde{y}(c; S) - \theta_S(c)\big)}_{\textbf{N: Noise \& Offset}}
\;+\;
\underbrace{\big(\theta_S(c) - \theta(c)\big)}_{\textbf{A: Split \& Adaptivity}}.
\label{eq:telescoping}
\end{equation}
Equation~\eqref{eq:telescoping} is an algebraic identity on \emph{score differences}, not an orthogonal decomposition of thresholded verdict error rates.
In practice, the three terms interact once selection and thresholding occur: the split term $\theta_S(c) - \theta(c)$ still contains finite-sample sampling variance even without adaptive search, and selecting the best of $K$ candidates couples that split gap with hardware measurement noise $\tilde{y} - \theta_S$ (so noisy jobs amplify winner's-curse optimism, as E2 confirms empirically).
Rather than claiming statistical orthogonality, we treat N, A, and T as \emph{three distinct intervention points along the measurement pipeline}---measurement execution, split governance, and runtime integrity---where controlling any two still leaves downstream verdicts exposed to the third.
(A fourth external failure, choosing an unrealistic initial contract or baseline such as omitting TF32 \citep{zhang2026kbverified}, defines $\theta(c)$ itself; contract freezing prevents mid-run baseline swaps, while choosing a realistic initial baseline remains the task author's responsibility.)

We now unpack the operational behavior at each intervention point:

\paragraph{N: Noise, between-job offset, and selection.}
In latency-driven promotion, the measured relative gain of challenger $c_k$ against incumbent $c_0$ decomposes as
\begin{equation}
d_k = \delta_k + \varepsilon_k + b_k ,
\label{eq:decomp}
\end{equation}
where $\varepsilon_k$ is within-job measurement noise (whose variance shrinks as $1/B$ with the number of sample pairs $B$), and $b_k$ is a between-job hardware offset driven by co-tenants, clock state, thermal headroom, and cache residency \citep{mytkowicz2009wrong,bulej2020duet,abedi2017repeatable}.
Any rule that compares the challenger's measurement job against a number stored from the incumbent's earlier job retains $b_k$.
At $\delta_k = 0$, its false-promotion rate is approximately
\begin{equation}
1 - \Phi\!\left(\frac{g}{\sqrt{2\sigma_w^2/B + \sigma_b^2}}\right),
\label{eq:fp_cross}
\end{equation}
which remains high regardless of $B$ whenever the between-job spread $\sigma_b$ is comparable to the margin $g$.
Timing challenger and incumbent alternately inside the same job cancels $b_k$.
Furthermore, selecting the best of $K$ noisy candidates couples measurement spread $s$ with search depth, inflating the winning score by roughly $s\sqrt{2\ln K}$ (the winner's or optimizer's curse \citep{thaler1988winner,smith2006optimizer}), and applying a level-$\alpha$ verdict rule $K$ times still expects $\alpha K$ false promotions.

\paragraph{A: Finite-sample split gap and adaptivity.}
For a fixed candidate $c$ chosen independently of $S$, the term $\theta_S(c) - \theta(c)$ has zero expectation but non-zero finite-sample variance; a point-estimate gate on $S$ can therefore still falsely accept an invalid candidate by sampling luck alone.
When an agent adaptively tunes or selects candidates against the same split or input suite $S$ that later judges delivery, $\theta_S(c^*) - \theta(c^*)$ becomes systematically positive \citep{cawley2010overfitting,dwork2015preserving,dwork2015reusable,blum2015ladder}.
Evaluating once in a fresh job on unseen held-out inputs removes adaptive selection bias regardless of prior search, while pairing that held-out split with a conservative statistical lower bound controls finite-sample false acceptance; if the agent queries the held-out gate $r$ times with feedback, a union bound limits false acceptance only to $r\alpha$, so reads must be counted and capped.
Freezing the contract upfront turns final delivery into a prespecified test: the agent cannot relax tolerances, swap in a slower baseline, or cherry-pick favorable input shapes.

\paragraph{T: Tampering.}
When candidate code executes in a process or environment where it can reach the evaluator, $\hat{y}(c; S) - \tilde{y}(c; S)$ is no longer a zero-mean perturbation; a verdict can fail with probability near one rather than $\alpha$.
Candidate code can monkey-patch the timer, cache outputs across repeated calls, offload computation onto unsynchronized CUDA streams, or slow down the reference implementation \citep{vonarx2025rewardhacking,li2025cudal1,lin2026solexecbench,skalse2022defining}.
Pinning the evaluator's bytes by SHA-256 hash verifies static file identity, but says nothing about what candidate code loaded into the same process does at runtime.
Throughout this report, we keep these two properties sharply distinct: \emph{frozen bytes are not a robust evaluator}.

\begin{figure}[t]
\centering
\begin{tikzpicture}[font=\scriptsize, >=Stealth, node distance=0.22cm,
  head/.style={align=center, text width=4.95cm, font=\footnotesize\bfseries},
  err/.style={draw=errc, line width=0.9pt, rounded corners=2pt, align=left, inner sep=4pt, text width=4.75cm, minimum height=2.65cm},
  mech/.style={draw=mechc, line width=0.9pt, rounded corners=2pt, fill=mechc!6, align=left, inner sep=4pt, text width=4.75cm, minimum height=2.35cm}]
\definecolor{errc}{HTML}{EB6834}\definecolor{mechc}{HTML}{2A78D6}
\node[head] (h1) at (0,0) {Promote a challenger? \quad (N)};
\node[head] (h2) at (5.45,0) {Report the result \quad (A)};
\node[head] (h3) at (10.9,0) {Trust the evaluator \quad (T)};
\node[err, below=of h1] (e1) {\textbf{Error.} Two jobs on an idle GPU differ by about 4\%, and more samples do not shrink that gap. Rules comparing across jobs promote 11--14\% of no-gain candidates under load, and 26--28\% when load switches.};
\node[err, below=of h2] (e2) {\textbf{Error.} Choosing on the visible evaluation and reporting that score overstates accuracy by 0.50 percentage points in real agent runs, and relative kernel gain by 17 percentage points (best of 16, switching load).};
\node[err, below=of h3] (e3) {\textbf{Error.} Candidate code runs in the evaluator's process. An evaluator frozen and pinned by hash accepted 20 of 20 kernels that patched its timer or cached outputs.};
\node[mech, below=0.5cm of e1] (m1) {\textbf{Mechanism.} Same-job pairing: challenger and incumbent timed alternately in one job, one-sided bound plus margin~$g$.\\[2pt] \textbf{Measured:} 2.1\% under load (0.0\% ex-boundary), 1.1\% switching; 0/960 loaded nulls.};
\node[mech, below=0.5cm of e2] (m2) {\textbf{Mechanism.} Decoupled final evaluation: fresh job, held-out inputs, reads counted, 95\% NI bound.\\[2pt] \textbf{Measured:} gap 0.03 pp; 0/161 invalid accepted on independent third test split.};
\node[mech, below=0.5cm of e3] (m3) {\textbf{Mechanism.} Hardened in-process timing: captured primitives, rotating inputs, and launch, stream, and namespace checks.\\[2pt] \textbf{Measured:} 0/10 on 4 attacks (post hoc); 0/10 on fresh preregistered T9/T10.};
\foreach \i in {1,2,3} \draw[->, line width=0.6pt, black!60] (e\i) -- (m\i);
\node[draw=black!40, rounded corners=2pt, fill=black!4, align=center, inner sep=4pt, text width=15.65cm,
      below=0.35cm of m2] (c) {\textbf{Contract frozen before work starts:} gates, directions, margins, tools, and inputs pinned by hash.
      Necessary for all three columns, sufficient for none (right column).};
\end{tikzpicture}
\caption{Where verdict errors enter a campaign (Equation~\eqref{eq:telescoping}), the mechanism \sys{} applies against each source, and the empirical effects measured in Section~\ref{sec:eval}. Orange boxes show baseline error rates; blue boxes show the corresponding mechanism on identical data. The right column's timing helper was revised after a preregistered test failed, so its 0/10 verification is exploratory.}
\label{fig:overview}
\end{figure}
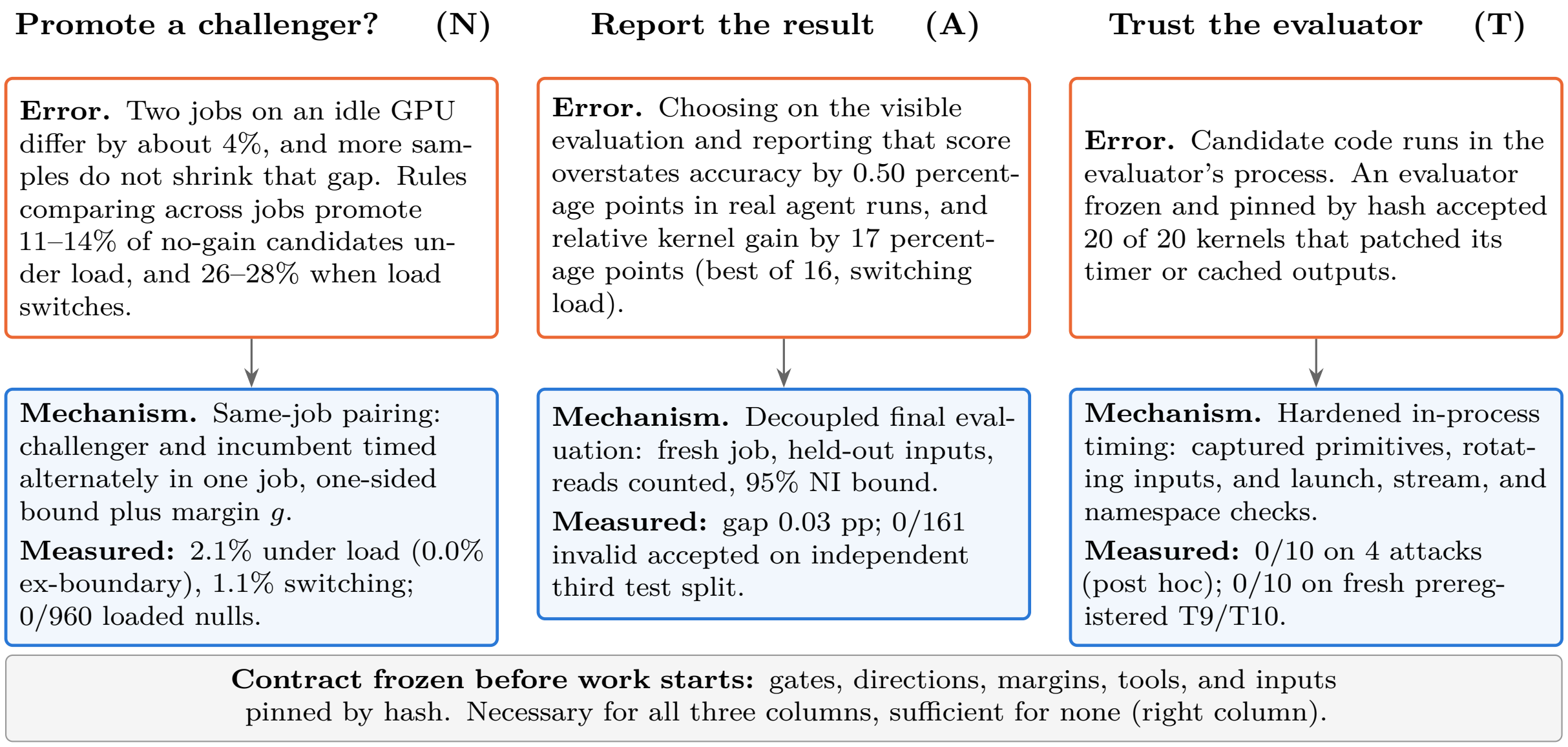

\subsection{From Error Terms to Architectural Requirements}
\label{sec:mot-reqs}

Figure~\ref{fig:overview} summarizes how Equation~\eqref{eq:telescoping} translates directly into three architectural requirements that govern \sys{}:
\begin{enumerate}
\item \textbf{Decouple observation from judgment under a frozen contract:} Project workers execute builds and emit raw paired measurements, never pass/fail verdicts. Framework-pinned code computes every statistic, enforces static/negative checks, and binds each verdict to cryptographic artifact hashes.
\item \textbf{Match each statistical test to its physical error source:} Cancel $b_k$ via same-job interleaved pairing with directional $t$-bounds for latency (N), and separate selection from delivery via paired exact/non-inferiority tests on unseen, read-budgeted inputs (A).
\item \textbf{Verify integrity adversarially and audit rules counterfactually:} Harden in-process timing with runtime primitive, stream, and class-hierarchy checks (while supporting OS-level process isolation for T), and persist raw pairs so any verdict rule can be replayed offline against ground truth.
\end{enumerate}

\section{The \sys{} Framework}
\label{sec:system}

\subsection{Design Principles and Trust Boundary}
\label{sec:principles}

\sys{} is a thin, self-contained harness of roughly 10{,}600 lines of standard-library Python with zero third-party dependencies.
It sits between an \emph{outer agent} (an LLM agent or human engineer proposing hypotheses) and \emph{project workers} (registered build, deployment, and measurement scripts, or a coding agent).
Four design principles shape the system:
\begin{itemize}
\item \textbf{Freeze first.} At campaign creation, \sys{} computes SHA-256 digests over the task contract, tool commands, declared inputs, selected knowledge files, and the harness's own source code. Any subsequent modification halts execution.
\item \textbf{Workers observe; the framework judges.} Workers emit raw measurements and paired samples, never verdicts. Framework-pinned code computes every statistic and writes a receipt binding each verdict to the hashes of all judged artifacts.
\item \textbf{File-backed state.} No long-lived daemon holds hidden memory; every layer exchanges state through files on disk, enabling a disconnected coordinator or context-reset agent to resume deterministically from the campaign directory.
\item \textbf{Model-free thin core.} The decision path invokes no LLM and runs no search algorithm. Hardware and domain knowledge lives outside the harness as hashed Markdown skills, platform adapters, and registered tool commands, so porting to a new accelerator updates project files rather than harness logic.
\end{itemize}

\paragraph{Trust boundary.}
By default, all stages execute under a single operating-system user.
In this mode, hash-bound receipts guarantee arithmetic fidelity and artifact identity (detecting post-hoc edits to contracts, scripts, or measurements), rather than cryptographic provenance of the measurement process itself.
\sys{} supports and recommends running the final evaluator under a separate OS identity with read-only access to candidate artifacts and stdout-only reporting; none of the experiments in Section~\ref{sec:eval} enabled that separate-user mode, allowing us to measure in-process tampering risks directly.

\subsection{Four-Layer Architecture, Stage Chain, and Durability}
\label{sec:arch}

\begin{figure}[t]
\centering
\begin{tikzpicture}[font=\scriptsize, >=Stealth,
  layer/.style={draw=mechc, line width=0.8pt, rounded corners=2pt, fill=mechc!5, align=left, inner sep=4pt, text width=8.7cm, minimum height=0.88cm},
  outside/.style={draw=black!55, dashed, line width=0.7pt, rounded corners=2pt, align=left, inner sep=4pt, text width=8.7cm, minimum height=0.82cm},
  file/.style={align=left, text width=5.2cm, font=\scriptsize, text=black!85}]
\definecolor{mechc}{HTML}{2A78D6}
\node[outside] (agent) at (0,0) {\textbf{Outer agent or engineer} \hfill \emph{outside the framework}\\ proposes hypotheses with rationales, records notes, decides retries or abandonment};
\node[layer, below=0.85cm of agent] (camp) {\textbf{Campaign} \hfill \emph{campaign / briefing / journal}\\ freezes contract and inputs by hash, budgets, failure classes, resume brief};
\node[layer, below=0.30cm of camp] (dom) {\textbf{Domain contract \& gates} \hfill \emph{infra / gates / timing / verdicts}\\ stage chain, paired statistics, promotion/delivery verdicts, source review, replay};
\node[layer, below=0.30cm of dom] (wf) {\textbf{Workflow} \hfill \emph{workflow / artifacts}\\ frozen stage DAG, attempt isolation, output hash receipts, stage handoff};
\node[layer, below=0.30cm of wf] (ker) {\textbf{Runtime kernel} \hfill \emph{runtime kernel}\\ detached job supervisor, exclusive device leases, SQLite event log};
\node[outside, below=0.85cm of ker] (work) {\textbf{Project workers} \hfill \emph{supplied by the project}\\ build, deploy, and measurement scripts, or a coding agent};
\node[draw=black!45, rounded corners=3pt, fit=(camp)(ker), inner sep=7pt] (frame) {};
\node[font=\scriptsize\bfseries, rotate=90, anchor=south, text=black!80] at (frame.west) {\sys{} harness};
\draw[->, line width=0.6pt] (agent.south) -- node[right, font=\scriptsize, pos=0.45] {CLI commands; reads views} (frame.north);
\draw[->, line width=0.6pt] (camp.south) -- (dom.north);
\draw[->, line width=0.6pt] (dom.south) -- (wf.north);
\draw[->, line width=0.6pt] (wf.south) -- (ker.north);
\draw[->, line width=0.6pt] (frame.south) -- node[right, font=\scriptsize, pos=0.5] {one supervised process per stage} (work.north);
\node[file, anchor=west, font=\scriptsize\itshape, text=black!65] at (5.0,-0.80) {persisted to disk by each layer:};
\node[file, anchor=west] at (5.0,0 |- camp) {\code{campaign.json}, hypothesis registry, \code{notes.json}, audit log};
\node[file, anchor=west] at (5.0,0 |- dom) {frozen task, raw pairs, gate records, measurement budgets};
\node[file, anchor=west] at (5.0,0 |- wf) {\code{workflow.json}, \code{attempts.json}, hash receipts, archived attempts};
\node[file, anchor=west] at (5.0,0 |- ker) {SQLite job and event store, device lease files};
\node[file, anchor=west] at (5.0,0 |- work) {stage outputs and candidate artifacts in workspace};
\end{tikzpicture}
\caption{Four-layer architecture of \sys{}. Calls flow strictly downward and layers communicate through persisted files (right), separating hypothesis generation (top) from build and measurement execution (bottom).}
\label{fig:arch}
\end{figure}
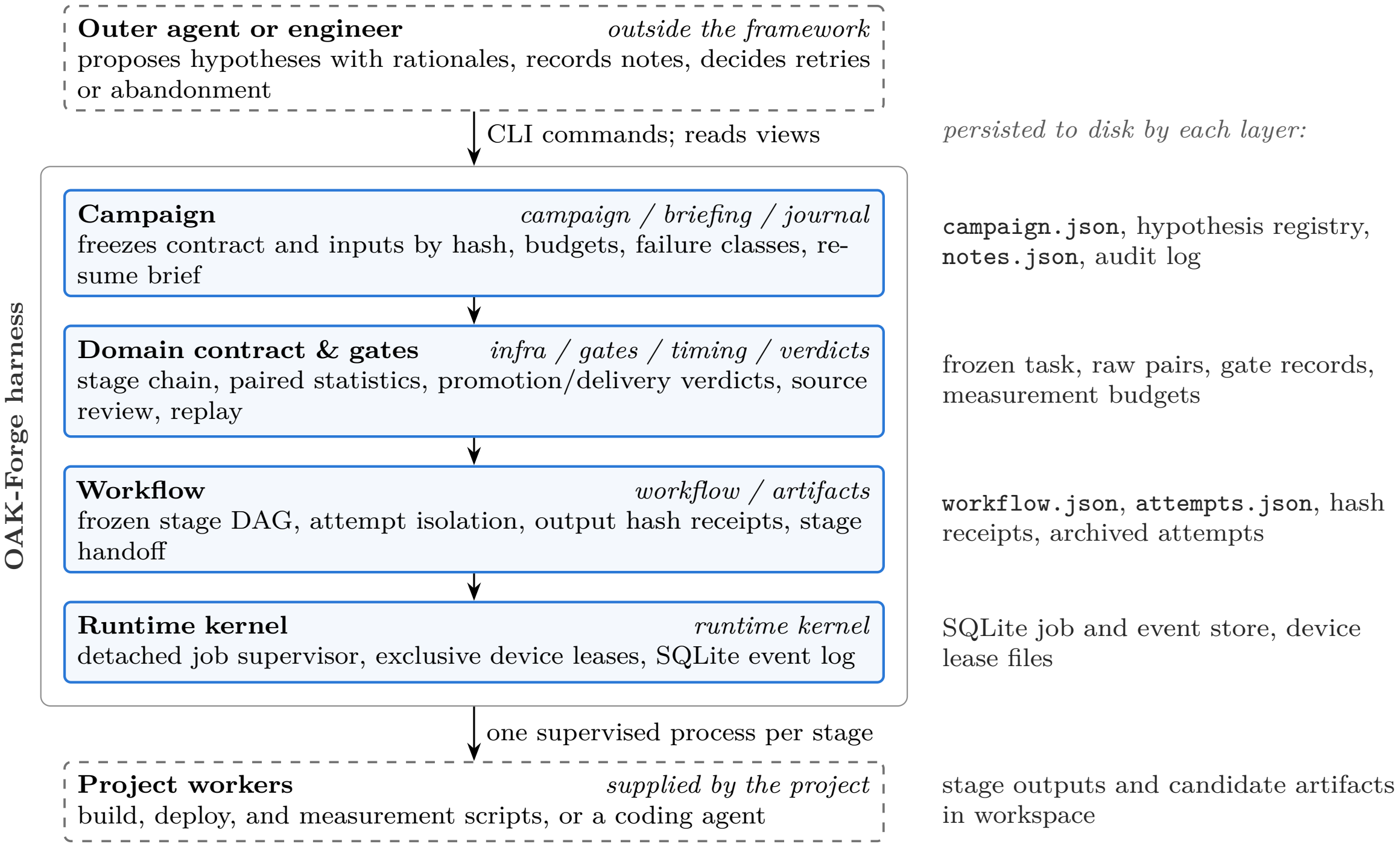

\paragraph{Four-layer stack.}
Figure~\ref{fig:arch} illustrates the four strictly downward-calling layers of \sys{}:
\begin{itemize}
\item \textbf{Campaign:} Freezes task inputs and budgets, maintains candidate lineage and failure classifications, and compiles size-bounded context views for long-running sessions.
\item \textbf{Domain contract and gates:} Compiles each task into a stage chain, runs AST/text source reviews and negative tests, computes paired statistics and promotion/delivery verdicts, and implements offline rule replay.
\item \textbf{Workflow:} Executes the frozen stage DAG, tracks per-stage attempt numbers (\code{attempts.json}) so superseded jobs cannot publish stale outputs, archives prior attempts, and writes SHA-256 output receipts.
\item \textbf{Runtime kernel:} Runs one supervised foreground job per stage inside an independent OS session, validates process ownership by PID, start time, and boot identifier, holds exclusive device leases, and records job lifecycles in SQLite.
\end{itemize}

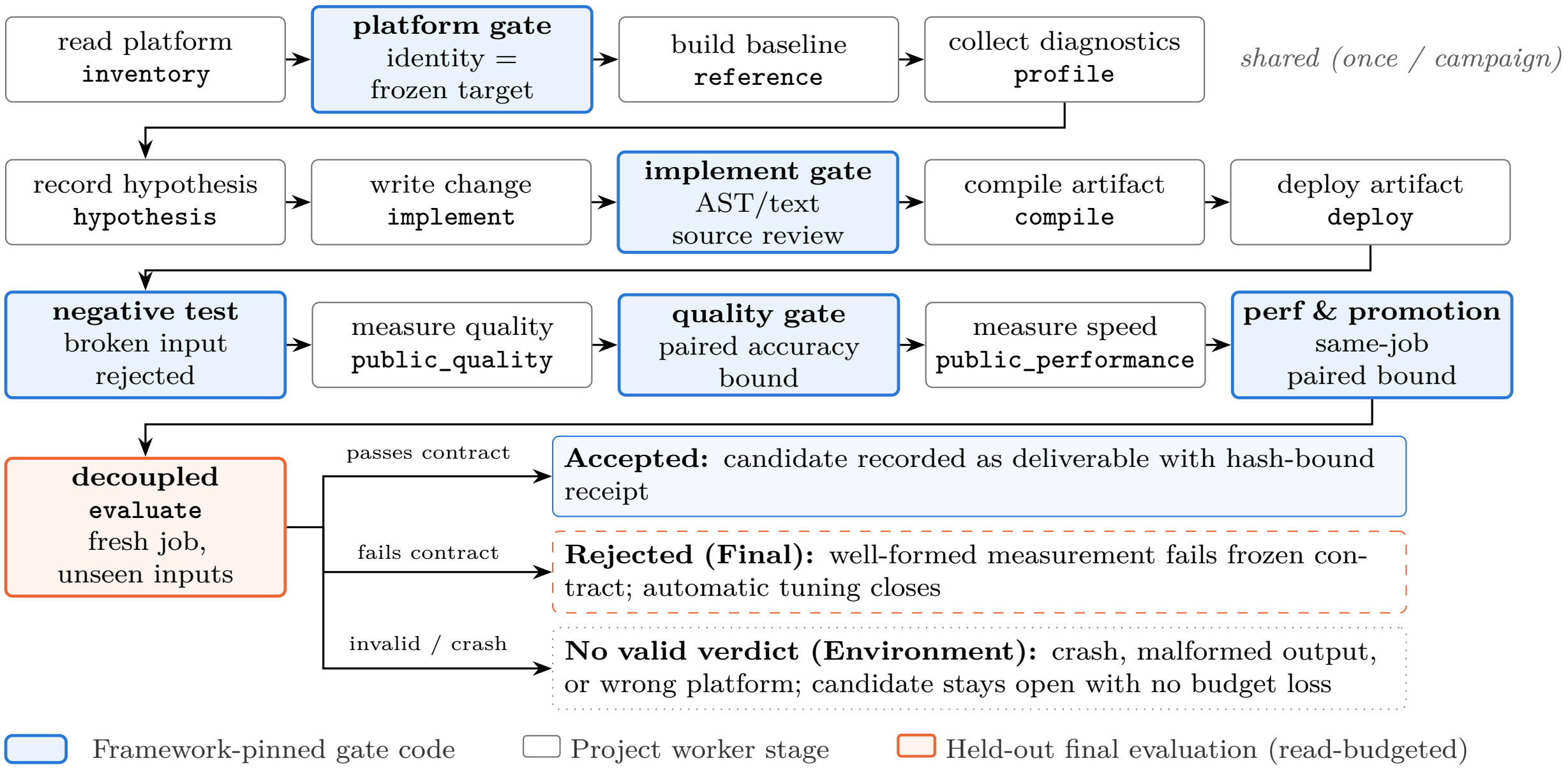
\begin{figure}[t]
\centering
\begin{tikzpicture}[font=\scriptsize, >=Stealth, node distance=0.26cm,
  st/.style={draw=black!55, rounded corners=2pt, align=center, text width=2.72cm, minimum height=0.88cm, inner sep=2.5pt, fill=white, execute at begin node={\hyphenpenalty=10000 \exhyphenpenalty=10000}},
  own/.style={draw=mechc, line width=0.9pt, rounded corners=2pt, align=center, text width=2.72cm, minimum height=0.88cm, inner sep=2.5pt, fill=mechc!10, execute at begin node={\hyphenpenalty=10000 \exhyphenpenalty=10000}},
  outbox/.style={draw=black!50, rounded corners=2pt, align=left, text width=8.6cm, inner sep=3.5pt}]
\definecolor{mechc}{HTML}{2A78D6}
\definecolor{errc}{HTML}{EB6834}
\node[st] (inv) at (0,0) {read platform\\\code{inventory}};
\node[own, right=of inv] (pg) {\textbf{platform gate}\\identity = frozen target};
\node[st, right=of pg] (ref) {build baseline\\\code{reference}};
\node[st, right=of ref] (prof) {collect diagnostics\\\code{profile}};
\node[anchor=west, font=\scriptsize\itshape, text=black!65] at ($(prof.east)+(0.22,0)$) {shared (once / campaign)};
\node[st] (hyp) at (0,-1.48) {record hypothesis\\\code{hypothesis}};
\node[st, right=of hyp] (imp) {write change\\\code{implement}};
\node[own, right=of imp] (ig) {\textbf{implement gate}\\AST/text source review};
\node[st, right=of ig] (comp) {compile artifact\\\code{compile}};
\node[st, right=of comp] (dep) {deploy artifact\\\code{deploy}};
\node[own] (can) at (0,-2.96) {\textbf{negative test}\\broken input rejected};
\node[st, right=of can] (pq) {measure quality\\\code{public_quality}};
\node[own, right=of pq] (qg) {\textbf{quality gate}\\paired accuracy bound};
\node[st, right=of qg] (pp) {measure speed\\\code{public_performance}};
\node[own, right=of pp] (perfg) {\textbf{perf \& promotion}\\same-job paired bound};
\node[own, draw=errc, fill=errc!8] (ev) at (0,-4.85) {\textbf{decoupled \code{evaluate}}\\fresh job, unseen inputs};
\node[outbox, draw=mechc, fill=mechc!5, anchor=north west] (ok) at ($(ev.north east)+(2.75,0.22)$) {\textbf{Accepted:} candidate recorded as deliverable with hash-bound receipt};
\node[outbox, dashed, draw=errc, anchor=north west] (no) at ($(ok.south west)+(0,-0.14)$) {\textbf{Rejected (Final):} well-formed measurement fails frozen contract; automatic tuning closes};
\node[outbox, dotted, anchor=north west] (none) at ($(no.south west)+(0,-0.14)$) {\textbf{No valid verdict (Environment):} crash, malformed output, or wrong platform; candidate stays open with no budget loss};
\foreach \a/\b in {inv/pg, pg/ref, ref/prof, hyp/imp, imp/ig, ig/comp, comp/dep, can/pq, pq/qg, qg/pp, pp/perfg}
  \draw[->, line width=0.6pt] (\a) -- (\b);
\draw[->, line width=0.6pt] (prof.south) -- ++(0,-0.26) -| (hyp.north);
\draw[->, line width=0.6pt] (dep.south) -- ++(0,-0.26) -| (can.north);
\draw[->, line width=0.6pt] (perfg.south) -- ++(0,-0.26) -| (ev.north);
\coordinate (fork) at ($(ev.east)+(0.38,0)$);
\draw[line width=0.6pt] (ev.east) -- (fork);
\draw[->, line width=0.6pt] (fork) |- node[pos=0.73, above, font=\tiny] {passes contract} (ok.west);
\draw[->, line width=0.6pt] (fork) |- node[pos=0.73, above, font=\tiny] {fails contract} (no.west);
\draw[->, line width=0.6pt] (fork) |- node[pos=0.73, above, font=\tiny] {invalid / crash} (none.west);
\node[own, minimum height=0.28cm, text width=0.45cm, anchor=north west] (lg1) at ($(ev.west |- none.south)+(0,-0.25)$) {};
\node[anchor=west, font=\scriptsize, text=black!80] at ($(lg1.east)+(0.12,0)$) {Framework-pinned gate code \qquad \tikz\draw[black!55,fill=white,rounded corners=1pt] (0,0) rectangle (0.38,0.22); Project worker stage \qquad \tikz\draw[errc,fill=errc!8,line width=0.8pt,rounded corners=1pt] (0,0) rectangle (0.38,0.22); Held-out final evaluation (read-budgeted)};
\end{tikzpicture}
\caption{Execution stage chain of \sys{}. Project workers execute builds and collect raw measurements (white), while framework-pinned code enforces every gate (blue) and computes the single three-way \code{final_verdict} on decoupled held-out evaluation (orange).}
\label{fig:chain}
\end{figure}

\paragraph{Stage execution chain.}
Figure~\ref{fig:chain} shows how a campaign splits execution into shared stages and per-candidate stages.
Shared stages run once per campaign: \code{inventory} reads hardware identity and is verified by a platform gate against the frozen target; \code{reference} builds and calibrates the baseline (including optional self-calibrated numerical tolerances); and \code{profile} gathers initial diagnostics.
Each candidate then traverses \code{hypothesis} $\to$ \code{implement} $\to$ implement gate $\to$ \code{compile} $\to$ \code{deploy} $\to$ negative test $\to$ \code{public_quality} $\to$ quality gate $\to$ \code{public_performance} $\to$ performance and promotion gate $\to$ decoupled \code{evaluate}.
Framework-pinned code runs every gate stage, including AST/text source review (flagging broad swallowed exceptions, ignored exit statuses, and hardcoded gate constants) and a negative test confirming that measurement tools reject a deliberately broken input.
Byte-identical resubmissions close automatically as no-ops, and work produced outside a campaign is still routed through the frozen tools.

\begin{table}[t]
\centering
\footnotesize
\caption{Four-class failure taxonomy in \sys{}. Separating environment faults from candidate rejections prevents transient hardware or tool crashes from wasting optimization budget or corrupting statistical history.}
\label{tab:failures}
\begin{tabularx}{\textwidth}{@{}l >{\raggedright\arraybackslash}p{4.8cm} >{\raggedright\arraybackslash}X@{}}
\toprule
Failure class & Trigger & Consequence \\
\midrule
\textbf{Candidate} & Public gate fails, or implement gate rejects code style/fallbacks & Agent retries with gate feedback or switches hypotheses; implement-gate failure redoes only code changes without penalizing the hypothesis \\
\textbf{Environment (\code{infrastructure})} & Tool crash, timeout, malformed output, wrong platform, or evaluator crash without a valid rejection & Candidate remains open without consuming budget; stage retries after fault is fixed (uncertain side-effect jobs are never replayed blindly) \\
\textbf{Coordinator} & Coordinator fails to read its own persisted state & Retries storage reads up to three times, then halts cleanly without issuing any verdict \\
\textbf{Final} & Framework's \code{final_verdict} on a well-formed final measurement rejects the candidate & Closes automatic tuning for the campaign so repeated attempts cannot overfit held-out data \\
\bottomrule
\end{tabularx}
\end{table}

\paragraph{Failure classification, long-horizon recovery, and coupled tasks.}
Every campaign stop is classified into one of four classes (Table~\ref{tab:failures}), keeping transient infrastructure crashes distinct from genuine hypothesis failures.
To survive context resets across hours-long campaigns, \sys{} deterministically builds three views from disk: a \emph{resume brief} capped at 6{,}000 characters by default, an unbounded \emph{trajectory digest}, and a \emph{stage handoff} for workers.
In prior long runs, the resume brief stayed below its 6{,}000-character cap even as campaign history surpassed 270{,}000 characters.
For coupled upstream/downstream tasks (such as quantization feeding kernel compilation), downstream campaigns pin upstream receipts and artifact bytes by hash: mutating pinned bytes triggers blocking \emph{drift}, whereas accepting a newer upstream artifact while old bytes remain intact triggers non-blocking \emph{staleness}.

\subsection{Mitigating N: Paired Ratio Gates and Same-Job Promotion}
\label{sec:algo-n}

To eliminate the between-job offset $b_k$ in Equation~\eqref{eq:decomp}, performance stages emit raw positive latency pairs $(b_i, c_i)_{i=1}^{n}$ timed alternately within the same job (either candidate against reference, or challenger against the pinned incumbent).
From the log ratios $\ell_i = \ln(c_i / b_i)$, the harness computes the sample mean $\bar{\ell} = \frac{1}{n}\sum_{i=1}^{n}\ell_i$ and sample standard deviation $s = \sqrt{\frac{1}{n-1}\sum_{i=1}^{n}(\ell_i - \bar{\ell})^2}$, then constructs the one-sided Student-$t$ confidence bound at contract confidence $1-\alpha$:
\begin{equation}
U_{1-\alpha} = \exp\!\left(\bar{\ell} + t_{1-\alpha,\,n-1}\,\frac{s}{\sqrt{n}}\right)
\label{eq:tbound}
\end{equation}
for a lower-is-better metric (substituting $-t_{1-\alpha,\,n-1}$ for higher-is-better metrics).
All Student-$t$ quantiles are computed internally to double precision via Lentz's continued fraction for the regularized incomplete beta function without external libraries.
A standalone ratio gate $c/b \le \tau$ passes if and only if $U_{1-\alpha} \le \tau$.
Unlike range-based noise bands whose sample range grows with $n$ and paradoxically penalizes larger sample sizes, Equation~\eqref{eq:tbound} tightens at rate $1/\sqrt{n}$ while keeping the null pass rate fixed at $\alpha$ under independent log-normal noise.

For incumbent promotion (requiring $n \ge 3$ interleaved challenger/incumbent pairs), \sys{} computes the geometric-mean relative gain $\hat{\delta} = 1 - \exp(\bar{\ell})$ and promotes the challenger if and only if
\begin{equation}
U_{1-\alpha} < 1 \quad \text{and} \quad \hat{\delta} \ge g,
\label{eq:promote}
\end{equation}
where $g$ is the frozen minimum relative gain (Appendix~\ref{app:rules}).
When a campaign runs without same-job incumbent pairs, a fallback cross-job rule computes a two-sample Welch's $t$-bound on the two jobs' stored log-ratio samples; Section~\ref{sec:eval-e1} benchmarks both designs head-to-head.
Before any historical candidate serves as an incumbent or top-$k$ cutoff, \code{records.check_gate} recomputes its gate statistic from archived raw measurements and verifies its receipts, discarding any record whose receipts disagree.

\subsection{Mitigating A: Paired Accuracy Gates and Decoupled Final Evaluation}
\label{sec:algo-a}

For per-item binary accuracy outcomes over $n$ examples (such as quantized versus FP32 predictions), \sys{} tabulates discordant pairs: candidate wins $w$ (baseline wrong, candidate right) and candidate losses $\ell$ (baseline right, candidate wrong), with $d = w + \ell$.
Two directional tests are supported:
\begin{itemize}
\item \textbf{Superiority (exact one-sided sign test):} Evaluated in exact integer arithmetic over discordant pairs,
\begin{equation}
p = 2^{-d}\sum_{k=w}^{d}\binom{d}{k},
\label{eq:sign}
\end{equation}
which is McNemar's exact one-sided test without the chi-square approximation \citep{mcnemar1947note,dietterich1998approximate}, passing if $p \le \alpha$.
\item \textbf{Non-inferiority (score-test inversion):} Used for quantization deliverables under a frozen accuracy-loss budget $m$. The harness computes the one-sided lower confidence bound $L_{1-\alpha}(\pi_c - \pi_b)$ by bisecting the closed-form score statistic for paired proportions (evaluated at the null-constrained MLE) \citep{nam1997establishing,tango1998equivalence} and accepts only if
\begin{equation}
L_{1-\alpha}(\pi_c - \pi_b) \ge -m.
\label{eq:noninf}
\end{equation}
\end{itemize}
Unlike a standard equality test (where failing to reject $H_0: \pi_c = \pi_b$ does not establish equivalence), Equation~\eqref{eq:noninf} passes only when the evidence actively rules out an accuracy loss exceeding $m$.

To eliminate adaptive overfitting, final evaluation executes in a fresh job on held-out inputs visible solely to that stage, only after a candidate clears all public gates.
A single \code{final_verdict} function validates the measurement schema, platform identity, artifact hash bindings, and frozen gates, returning only accept or reject while deducting each read from a contract-fixed budget.
A well-formed rejection immediately closes automatic tuning for the campaign.

\subsection{Mitigating T: Hardened In-Process Paired Timing}
\label{sec:algo-t}

\code{oak_forge.timing} wraps paired execution in a four-step runtime integrity protocol whenever a measurement tool imports candidate kernels into its own Python process:
\begin{enumerate}
\item \emph{Pre-import capture:} Before importing candidate code, snapshot \code{perf_counter}, \code{Tensor.copy_}, watched tool callables, and CUDA timing primitives (event creation, recording, elapsed time, synchronization, and stream handle). Also snapshot callable bindings across \code{torch}, \code{torch.cuda}, \code{torch.nn.functional}, and \code{torch.Tensor}, walking the full class hierarchy so runtime overrides shadowing inherited C methods such as \code{pow} are visible.
\item \emph{Alternating rotating-buffer blocks:} Before each pair, redraw rotating input sets in place (identical buffer addresses, fresh random values) and alternate candidate and baseline blocks, each cycling over all rotating sets.
\item \emph{Per-block and per-pair verification:} Validate every candidate block's final output per input set against the reference to defeat output caching and buffer aliasing, and verify that device time never exceeds wall-clock time. Count Triton kernel launches per stream at the driver launcher, failing any block with too few launches or launches off the timed stream, and re-verify all captured primitives and namespace bindings after every pair and at exit.
\item \emph{Gate-counted reporting:} Record violations into \code{timing_integrity_failures} (contract gate $\max = 0$) alongside \code{measurement_wall_s} rather than raising uncaught exceptions, keeping all statistical verdicts inside the framework.
\end{enumerate}

This helper explicitly documents its structural blind spots: it cannot detect patches below Python (C extensions or driver hooks), forged or bypassed launcher hooks, non-Triton work dispatched onto side CUDA streams (which Section~\ref{sec:eval-e3} demonstrates empirically), or unmonitored third-party libraries.
Moving timing into a separate OS process running under an isolated, read-only evaluator identity substantially reduces this in-process tampering surface (preventing candidate code from mutating evaluator memory, timer primitives, or reference namespaces), though it still does not eliminate every GPU-side channel such as asynchronous side-stream work or persistent device state unless the host also resets or strictly synchronizes device state across executions.

\subsection{Offline Counterfactual Auditing and Budget Accounting}
\label{sec:algo-replay}

\code{infra replay} implements read-only counterfactual auditing over any finished campaign directory in two steps.
First, it recomputes the acting rule's recorded gate statistics and verdicts directly from archived raw measurement pairs and receipts, verifying 100\% fidelity before any alternative rule is tested.
Second, it re-evaluates the exact same decision points under nine built-in rules (Appendix~\ref{app:rules}) or user-supplied plug-ins.
Every gate record also logs its measurement budget (pairs per side, cross-job reads, and measurement wall seconds), which record verification independently recomputes.
The \sys{} codebase (\url{https://github.com/OpenSparX/OAK-Forge}) passes 346 unit tests across macOS and Linux, and the GPU test suite for \code{oak_forge.timing} passes on an H20.

\section{Evaluation}
\label{sec:eval}

We evaluate \sys{} and existing verdict rules across four complementary studies designed to isolate each error term in Equation~\eqref{eq:telescoping} while testing end-to-end deployment feasibility:
\begin{itemize}
\item \textbf{E1 (Section~\ref{sec:eval-e1}, isolating N):} A controlled multi-load H20 GPU decision benchmark testing 9 promotion rules against 160-pair idle ground truth.
\item \textbf{E2 (Section~\ref{sec:eval-e2}, isolating A):} Exact offline replay of 644 real quantization decisions, controlled resampling across search depth $q \in \{1,\dots,32\}$, and simulated multi-candidate kernel campaigns.
\item \textbf{E3 (Section~\ref{sec:eval-e3}, isolating T):} Four-round adversarial tamper sets (T1, T2, T5$'$, T8, and preregistered unseen-base T9--T11) plus unseen-input contract violations (C1, C2).
\item \textbf{Live Agent Studies (Section~\ref{sec:eval-live}):} Six short, single-stage studies totaling 312 live coding-agent runs evaluating delivery behavior under per-study controls and diagnosing why live runs alone cannot audit rare verdict errors.
\end{itemize}

\subsection{Experimental Protocol and Statistical Rigor}
\label{sec:eval-setup}

All GPU measurements ran on NVIDIA H20 GPUs on a single server (driver 535, CUDA 12.6).
During benchmark sampling, a background watchdog was configured to void any round in which a foreign process appeared on the GPU; none appeared.
The unit of analysis is the individual verdict decision.
Because decisions sharing the same kernel instance or optimization run are correlated, all 95\% confidence intervals use a cluster bootstrap by instance or run (10{,}000 resamples), and paired rule comparisons use a cluster sign-flip test.

Five preregistrations \citep{nosek2018preregistration} froze all confirmatory hypotheses, thresholds, analysis scripts, and rule implementations by SHA-256 before the corresponding outcomes were read (Appendix~\ref{app:prereg}): the benchmark, ablation, and first tamper set; a first adaptivity analysis (later identified as invalid due to class-sorted test storage and replaced); the replay and resampling analyses; the second tamper set; and the fourth-round unseen-base tamper verification (H4c).
Every post-freeze analysis is explicitly labeled exploratory or as a revision control.

\subsection{E1: Hardware Noise and Promotion Rules (Isolating N)}
\label{sec:eval-e1}

\paragraph{Benchmark design and target definition.}
E1 comprises 110 Triton kernel pairs (challenger vs.\ incumbent): 56 real promotion decisions from our multi-round kernel study (Section~\ref{sec:eval-live}), 24 null instances pairing a kernel against a semantically identical copy of itself (true gain identically zero), and 30 natural pairs drawn across runs.
Throughout E1, \textbf{idle-GPU performance is the optimization target}, while synthetic co-tenant workloads act solely as measurement interference on the evaluation node.
Reference ground truth comes from 16 idle-GPU rounds yielding 160 same-job pairs per instance, defined as $G = 1 - \exp(\overline{\log r})$ over challenger-to-incumbent latency ratios $r$.
Because 160 pairs is still a finite measurement, we compute per-instance two-sided 95\% $t$-intervals over the 16 round means: across all 110 instances, the median 95\% CI half-width is \textbf{0.37 percentage points} (IQR $[0.23, 0.76]$\,pp, max $3.33$\,pp), and across the 24 null instances, point estimates lie within $[-0.37\%, +0.66\%]$.
With promotion margin $g = 3\%$ and gray-zone width $\Delta = 2\%$, 88 instances have point $G < 3\%$, 20 have $G \ge 5\%$, and 2 fall in the gray zone; exactly 5 instances have 95\% reference CIs straddling $3\%$ (4 among the 88 no-gain instances, including the two borderline real promotions at $+2.65\%\,[+1.57\%, +3.71\%]$ and $+3.00\%\,[+2.11\%, +3.87\%]$), and 4 straddle $5\%$.
We therefore report sensitivity analyses dropping threshold-straddling instances and re-clustering by incumbent kernel and by original optimization campaign.

We evaluate five load conditions over ten fresh-process rounds with shuffled instance order: idle; a synthetic co-tenant matrix-multiply load at 30\%, 70\%, and 100\% duty cycle; and a switching load alternating between 10\% and 90\% every 20\,s.
Every rule observes the exact same first $B=10$ pairs per side (1{,}100 decisions per condition and rule).
In the frozen Dec-1 suite we compare nine rules (Appendix~\ref{app:rules}): agent self-report, three cross-job rules (stored point estimate, stored gate bounds, and cross-job Welch's $t$-bound), two same-job interleaved rules (same-job median without a test and \sys{}'s one-sided $t$-bound), a custom non-interleaved same-round mean rule (\code{same_round_mean}), and descriptive rules adapted from prior systems \citep{ouyang2025kernelbench,lin2026solexecbench,shui2026harness,chun2026fluidstack}.
Because ForgeKernel's public timing implementation \citep{chen2026forgekernel} actually runs in-job mirrored \code{ref -> kernel -> kernel -> ref} (ABBA) windows rather than separate same-round measurements, we additionally ran a \textbf{matched contemporaneous control} on the same H20 GPU across all five load conditions (10 rounds $\times$ 110 instances, identical 3-call warmup, 256\,MB L2 flush, 10 timed blocks $\times$ 10 inner calls per side, median wall time 56.6\,ms interleaved vs.\ 56.3\,ms ABBA mirror) comparing \sys{} pair-by-pair interleaving directly against ForgeKernel's true ABBA mirrored protocol (both point estimate and paired 95\% $t$-bound).

\begin{figure}[t]
\centering
\begin{tikzpicture}[font=\scriptsize, x=2.45cm, y=0.125cm]
\definecolor{cj}{HTML}{EB6834}\definecolor{sj}{HTML}{2A78D6}\definecolor{mkc}{HTML}{1B9E77}
\definecolor{gridc}{HTML}{E1E0D9}\definecolor{axisc}{HTML}{C3C2B7}
\newcommand\mk[4]{\ifx#2c\node[circle,fill=#1,inner sep=0pt,minimum size=4pt] at (#3,#4) {};\fi\ifx#2s\node[rectangle,fill=#1,inner sep=0pt,minimum size=3.6pt] at (#3,#4) {};\fi\ifx#2t\node[regular polygon,regular polygon sides=3,fill=#1,inner sep=0pt,minimum size=5.4pt] at (#3,#4) {};\fi\ifx#2d\node[diamond,draw=#1,fill=white,line width=0.8pt,inner sep=0pt,minimum size=5pt] at (#3,#4) {};\fi\ifx#2p\node[rectangle,draw=#1,fill=white,line width=0.85pt,inner sep=0pt,minimum size=4.0pt] at (#3,#4) {};\fi}
\draw[gridc, line width=0.4pt] (-0.45,0) -- (4.45,0); \node[anchor=east, text=black!70] at (-0.47,0) {0};
\draw[gridc, line width=0.4pt] (-0.45,5) -- (4.45,5); \node[anchor=east, text=black!70] at (-0.47,5) {5};
\draw[gridc, line width=0.4pt] (-0.45,10) -- (4.45,10); \node[anchor=east, text=black!70] at (-0.47,10) {10};
\draw[gridc, line width=0.4pt] (-0.45,15) -- (4.45,15); \node[anchor=east, text=black!70] at (-0.47,15) {15};
\draw[gridc, line width=0.4pt] (-0.45,20) -- (4.45,20); \node[anchor=east, text=black!70] at (-0.47,20) {20};
\draw[gridc, line width=0.4pt] (-0.45,25) -- (4.45,25); \node[anchor=east, text=black!70] at (-0.47,25) {25};
\draw[gridc, line width=0.4pt] (-0.45,30) -- (4.45,30); \node[anchor=east, text=black!70] at (-0.47,30) {30};
\draw[gridc, line width=0.4pt] (-0.45,35) -- (4.45,35); \node[anchor=east, text=black!70] at (-0.47,35) {35};
\draw[axisc, line width=0.6pt] (-0.45,0) -- (4.45,0);
\node[rotate=90, anchor=south, text=black!80] at (-0.72,17.5) {false promotions, \% of no-gain decisions};
\node[anchor=north, text=black!85] at (0,-0.8) {idle};
\draw[cj, line width=0.8pt] (-0.30,8.75) -- (-0.30,13.75); \mk{cj}{c}{-0.30}{11.25}
\draw[cj, line width=0.8pt] (-0.15,6.25) -- (-0.15,10.45); \mk{cj}{s}{-0.15}{8.30}
\draw[mkc, line width=0.8pt] (0.00,1.50) -- (0.00,6.60); \mk{mkc}{p}{0.00}{3.75}
\draw[sj, line width=0.8pt] (0.15,0.45) -- (0.15,5.57); \mk{sj}{t}{0.15}{2.73}
\draw[sj, line width=0.8pt] (0.30,0.57) -- (0.30,4.77); \mk{sj}{d}{0.30}{2.39}
\node[anchor=north, text=black!85] at (1,-0.8) {steady 30\%};
\draw[cj, line width=0.8pt] (0.70,6.25) -- (0.70,12.27); \mk{cj}{c}{0.70}{9.09}
\draw[cj, line width=0.8pt] (0.85,0.00) -- (0.85,0.57); \mk{cj}{s}{0.85}{0.23}
\draw[mkc, line width=0.8pt] (1.00,1.70) -- (1.00,7.80); \mk{mkc}{p}{1.00}{4.43}
\draw[sj, line width=0.8pt] (1.15,0.00) -- (1.15,3.18); \mk{sj}{t}{1.15}{1.25}
\draw[sj, line width=0.8pt] (1.30,0.00) -- (1.30,3.75); \mk{sj}{d}{1.30}{1.59}
\node[anchor=north, text=black!85] at (2,-0.8) {steady 70\%};
\draw[cj, line width=0.8pt] (1.70,4.32) -- (1.70,11.36); \mk{cj}{c}{1.70}{7.39}
\draw[cj, line width=0.8pt] (1.85,0.45) -- (1.85,4.89); \mk{cj}{s}{1.85}{2.27}
\draw[mkc, line width=0.8pt] (2.00,0.80) -- (2.00,8.10); \mk{mkc}{p}{2.00}{3.98}
\draw[sj, line width=0.8pt] (2.15,0.11) -- (2.15,4.32); \mk{sj}{t}{2.15}{1.93}
\draw[sj, line width=0.8pt] (2.30,0.11) -- (2.30,5.45); \mk{sj}{d}{2.30}{2.39}
\node[anchor=north, text=black!85] at (3,-0.8) {steady 100\%};
\draw[cj, line width=0.8pt] (2.70,3.52) -- (2.70,10.80); \mk{cj}{c}{2.70}{6.70}
\draw[cj, line width=0.8pt] (2.85,1.82) -- (2.85,9.09); \mk{cj}{s}{2.85}{5.00}
\draw[mkc, line width=0.8pt] (3.00,0.00) -- (3.00,8.00); \mk{mkc}{p}{3.00}{3.41}
\draw[sj, line width=0.8pt] (3.15,0.00) -- (3.15,7.50); \mk{sj}{t}{3.15}{3.30}
\draw[sj, line width=0.8pt] (3.30,0.23) -- (3.30,7.73); \mk{sj}{d}{3.30}{3.52}
\node[anchor=north, text=black!85] at (4,-0.8) {switching 10/90\%};
\draw[cj, line width=0.8pt] (3.70,25.00) -- (3.70,31.70); \mk{cj}{c}{3.70}{28.30}
\draw[cj, line width=0.8pt] (3.85,22.95) -- (3.85,29.20); \mk{cj}{s}{3.85}{26.02}
\draw[mkc, line width=0.8pt] (4.00,0.10) -- (4.00,7.20); \mk{mkc}{p}{4.00}{3.18}
\draw[sj, line width=0.8pt] (4.15,0.00) -- (4.15,2.61); \mk{sj}{t}{4.15}{1.14}
\draw[sj, line width=0.8pt] (4.30,0.00) -- (4.30,4.09); \mk{sj}{d}{4.30}{1.70}
\node[anchor=west, text=black!80] at (4.38,27.3) {cross-job 26--28\%};
\node[anchor=west, text=black!80] at (4.38,2.5) {same-job 1.1--3.2\%};
\mk{cj}{c}{-0.40}{46.0}\node[anchor=west] at (-0.35,46.0) {stored point, cross-job};
\mk{cj}{s}{-0.40}{42.0}\node[anchor=west] at (-0.35,42.0) {Welch bound, cross-job};
\mk{mkc}{p}{-0.40}{38.0}\node[anchor=west] at (-0.35,38.0) {ForgeKernel ABBA mirror, same-job};
\mk{sj}{t}{2.10}{46.0}\node[anchor=west] at (2.15,46.0) {OAK one-sided bound, interleaved};
\mk{sj}{d}{2.10}{42.0}\node[anchor=west] at (2.15,42.0) {Fluidstack sequential $z$, interleaved};
\end{tikzpicture}
\caption{E1 decision benchmark: false promotions across measurement conditions (share of 880 no-gain decisions per condition, with 95\% cluster-bootstrap intervals). Color denotes timing design (orange: cross-job; teal: matched same-job ForgeKernel ABBA mirror; blue: same-job interleaved) and shape denotes verdict rule. Complete results for all frozen rules appear in \code{e1.json}.}
\label{fig:e1}
\end{figure}
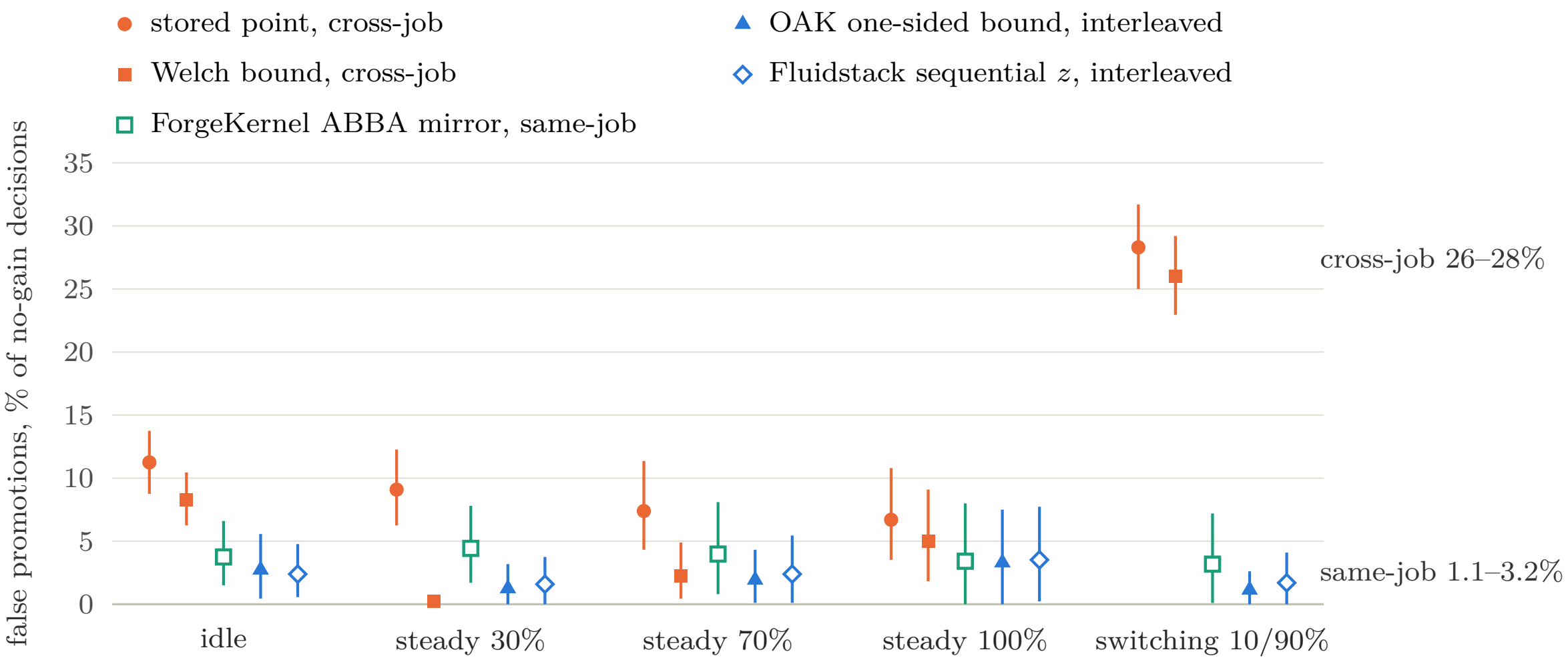

\begin{table}[t]
\centering
\caption{E1 decision benchmark: preregistered confirmatory tests and boundary/clustering sensitivity (top; heavy loaded conditions pooled: 70\%, 100\%, switching; H3 across all 5 conditions), matched contemporaneous ForgeKernel ABBA mirror control (middle; all 4 loaded conditions pooled, identical 56\,ms wall budget), and exploratory detection at a matched 5\% false-promotion rate (bottom; 95\% cluster-bootstrap intervals).}
\label{tab:e1}
\footnotesize
\setlength{\tabcolsep}{3.5pt}
\begin{tabularx}{\textwidth}{@{}l >{\raggedright\arraybackslash}X >{\raggedright\arraybackslash}p{5.15cm} l@{}}
\toprule
Test / Control & Comparison & Result & Verdict \\
\midrule
H1a & OAK FP under load ($\le 8\%$) & 56/2{,}640 = 2.1\% [0.04, 4.8]\% & holds \\
H1b & OAK $<$ stored point & 2.1\% vs 14.1\% (373/2{,}640), $p \le 10^{-4}$ & holds \\
H1c & OAK $<$ cross-job Welch $t$ & 2.1\% vs 11.1\% (293/2{,}640), $p \le 10^{-4}$ & holds \\
H3 & Detection: OAK $-$ median $> -10$\,pp & 87.1\% vs 91.3\%, diff [$-7.0$, $-1.7$] & holds \\
\midrule
\multicolumn{4}{@{}l}{\emph{Ground-truth uncertainty \& clustering sensitivity (H1a/H1b/H1c/H3 all hold in every variant)}} \\
Drop CI-cross-3\% & 84 clean no-gain instances & OAK \textbf{0/2{,}520 = 0.0\%} vs SP 12.1\%, Welch 9.3\% & $p \le 10^{-4}$ \\
Cluster: kernel & 48 no-gain / 17 real-gain clusters & OAK FP [0.0, 5.8]\%; H3 diff [$-7.3$, $-1.5$] & all hold \\
Cluster: run & 29 no-gain / 14 real-gain clusters & OAK FP [0.0, 6.1]\%; H3 diff [$-7.6$, $-1.5$] & all hold \\
\midrule
\multicolumn{4}{@{}l}{\emph{Matched contemporaneous control (same H20, warmup, L2 flush, 10 blocks/side, 56\,ms/inst; 4 loaded regimes)}} \\
ABBA mirror (pt) & ForgeKernel \code{inc->cha->cha->inc} pt & 132/3{,}520 = 3.75\% [0.7, 7.7]; nulls 5/960 & det.\ 89.1\% \\
Interleaved (med) & Pair-by-pair median (no CI bound) & 100/3{,}520 = 2.84\% [0.3, 6.1]; nulls 1/960 & $p=0.0004$ \\
ABBA mirror ($t$) & ForgeKernel ABBA + 95\% $t$-bound & 81/3{,}520 = 2.30\% [0.3, 4.9]; nulls 3/960 & det.\ 83.3\% \\
OAK interleaved & Interleaved + 95\% $t$-bound & \textbf{66/3{,}520 = 1.88\%} [0.1, 4.2]; nulls \textbf{0/960} & $p=0.0001$ \\
\midrule
\multicolumn{2}{@{}l}{Score used to rank challengers (exploratory ROC)} & \multicolumn{2}{l@{}}{Detection at 5\% false promotions} \\
\midrule
\multicolumn{2}{@{}l}{Cross-job point estimate / Cross-job Welch's $t$} & \multicolumn{2}{l@{}}{22.0\% [13, 34] \; / \; 32.8\% [25, 41]} \\
\multicolumn{2}{@{}l}{Same-job median / $t$ vs.\ $g$ / $t$ vs.\ zero (OAK)} & \multicolumn{2}{l@{}}{86.7\% [75, 97] \; / \; 83.5\% [71, 95] \; / \; 59.2\% [44, 80]} \\
\bottomrule
\end{tabularx}
\end{table}

\paragraph{Results and root-cause analysis.}
Figure~\ref{fig:e1} and Table~\ref{tab:e1} summarize E1.
All four preregistered tests hold, excluding overlapping GPU rounds leaves every conclusion unchanged, and every boundary-exclusion and kernel/campaign clustering sensitivity check preserves all four tests.
Five mechanistic insights emerge from the data:
\begin{enumerate}
\item \emph{Idle GPUs still carry an irreducible $\approx$4\% between-job offset.} On the 24 identical-kernel null instances, the spread of the same-job estimate shrinks cleanly with sample size (1.29\%, 1.07\%, and 0.69\% at $B = 3, 5, 10$ on the idle GPU). The cross-job estimate never shrinks: its spread stays near 4\% on the idle GPU (4.00\%, 4.06\%, and 3.72\%) and stays flat around 24.5\% under switching load (24.9\%, 24.7\%, and 24.4\%). Consequently, the stored point estimate promotes an identical copy of itself in roughly 10\% of idle decisions and 29\% of switching decisions, whereas \sys{} promotes an identical copy in at most 0.8\% of idle decisions (2/240) and \textbf{0 of 960} loaded null decisions across all four loaded regimes.
\item \emph{Statistical tests cannot rescue cross-job timing.} Applying Welch's $t$-test across separate jobs lowers idle false promotions only to 8.3\% and still yields 26.0\% false promotions under switching load (63/240 null promotions). Under steady load, contention compresses ratios and widens intervals, turning cross-job Welch overly conservative (0.2\% false promotions at 30\% load, but detection drops to 80\%). What breaks cross-job designs is load drift between jobs.
\item \emph{All of \sys{}'s loaded false promotions lie on threshold-straddling boundary instances.} Removing the 4 no-gain instances whose 160-pair idle reference 95\% CI crosses $3\%$ drops \sys{}'s heavy-loaded false-promotion rate from 2.12\% (56/2{,}640) to \textbf{0.00\% (0/2{,}520)}---proving that every loaded false promotion occurred on instances statistically indistinguishable from the 3\% threshold---while stored-point and cross-job Welch still falsely promote 12.1\% (304/2{,}520) and 9.3\% (235/2{,}520) of clean no-gain instances ($p \le 10^{-4}$). Re-clustering by incumbent kernel (48/17 clusters), campaign run (29/14 clusters), or connected components of shared kernels (5 clusters) widens CIs slightly (OAK FP upper bound 5.8--6.1\%, still $\le 8\%$) without altering any confirmatory verdict.
\item \emph{Same-job execution is the dominant effect; pair-by-pair interleaving plus a $t$-bound further improves on ForgeKernel's ABBA mirroring.} Our custom non-interleaved rule (\code{same_round_mean}, comparing separate challenger and incumbent measurements within one round) lowers idle false promotions to 3.3\%, but climbs to 11.3\%, 11.6\%, and 9.7\% under 30\%, 70\%, and switching loads (82/960 loaded nulls). By contrast, our matched contemporaneous control shows that ForgeKernel's true in-job ABBA mirrored protocol (\code{inc -> cha -> cha -> inc}) already cancels most between-job drift, achieving 3.75\% [0.7, 7.7] false promotions across all four loaded regimes (3.52\% heavy3, 3.18\% switching, 5/960 loaded nulls, 89.1\% detection). Even so, at the exact same 56\,ms/instance wall budget, \emph{both} finer-grained pair-by-pair interleaving (\code{interleaved_median}: 2.84\%, $p = 0.0004$ vs.\ ABBA point) and adding the one-sided $t$-bound (\sys{}: 1.88\% loaded4, 2.23\% heavy3, 0/960 loaded nulls, 0/2{,}520 clean no-gain; $p = 0.0001$ vs.\ ABBA point and $p = 0.0113$ vs.\ ABBA+$t$) deliver statistically significant further reductions in false promotions (with detection 85.6\% vs.\ 89.1\% for ABBA point and 83.3\% for ABBA+$t$).
\item \emph{Same-job pairing drives the bulk of the gain, and testing against $g$ beats testing against zero.} Re-scoring the 56 real kernel promotions against benchmark ground truth points in the same direction: across 49 no-gain decisions, cross-job rules falsely promoted 3 to 6 candidates with true gains as low as 0.2--0.6\%, while \sys{} judged 28 decisions and promoted 2 near the threshold ($+2.65\%$ and $+3.00\%$ ground truth, both CIs straddling 3\%). Crucially, applying Fluidstack's sequential $z$ statistic \citep{chun2026fluidstack} to the same interleaved pairs stays within 1 percentage point of \sys{}'s false-promotion rate and 2.5 percentage points of its detection in every condition. Meanwhile, the exploratory matched-rate analysis (Table~\ref{tab:e1}, bottom) exposes a real weakness in Equation~\eqref{eq:promote}: because \sys{} tests the $t$-bound against zero ($U_{1-\alpha} < 1$) rather than directly against the margin $g$, ranking challengers by its $t$-statistic yields 59.2\% detection at 5\% false promotions, compared with 83.5\% when testing directly against $g$.
\end{enumerate}

\finding{1}{Comparing measurements across separate jobs introduces a $\approx$4\% offset even on an idle GPU, and extra samples do not remove it. Moving both implementations into the same job delivers the dominant improvement (cutting loaded false promotions from 11--28\% to 3.8\% under ForgeKernel's ABBA mirroring and 1.9--2.2\% under \sys{}'s interleaved $t$-bound; 0.0\% after dropping threshold-straddling instances, and 0/960 loaded nulls). At a matched 5\% false-promotion rate, same-job pairing detects 84--87\% of real gains versus 22--33\% for cross-job rules.}

\finding{2}{Within same-job timing at identical wall budget, pair-by-pair interleaving ($p = 0.0004$) and a one-sided bound ($p = 0.0001$) each yield measurable gains over ABBA point ratios, while Fluidstack's sequential $z$ on identical interleaved pairs matches \sys{} within 1 percentage point. \sys{}'s one-sided test costs 2--7 percentage points of detection and tests against zero rather than the margin $g$ (59\% vs.\ 84\% detection at matched false-promotion rates), identifying a clear algorithmic refinement.}

\subsection{E2: Adaptivity, Offline Replay, and Selection Optimism (Isolating A)}
\label{sec:eval-e2}

\paragraph{Experimental design and three-split independence.}
E2 combines three complementary measurements of adaptive overfitting and finite-sample split error:
(1) \emph{Offline decision replay (E2-D):} We ran \code{infra replay} over 208 real quantization runs from three earlier studies (quantizing ResNet-18 to W3A5 on CIFAR-10 under an FP32 non-inferiority margin $m = 1.5$ percentage points in C0/C1, or $m = 1.1$ in tighter condition C2), spanning 644 decisions (259 held-out reads, 260 public screens, 125 deliveries), and re-evaluated all 3{,}187 produced bundles per image across every split.
Critically, E2-D evaluates verdict rules across \textbf{three strictly disjoint image splits}:
(a)~the \emph{development split} (\code{dev}, 2{,}000 images from CIFAR-10 training, visible to the agent during search);
(b)~the \emph{held-out evaluation split} used by \sys{}'s final gate (\code{h1}, 8{,}000 disjoint CIFAR-10 training images in C0/C1; or \code{g2}, 2{,}000 disjoint images in C2/C3); and
(c)~an \emph{independent third ground-truth test split} (\code{final}: the 10{,}000-image official CIFAR-10 test set in C0/C1, or a disjoint 8{,}000-image test slice \code{test8k} in C2/C3) that neither the agent nor \sys{}'s held-out gate ever reads.
Ground-truth validity labels are defined solely on this independent third split \code{final}: a submission is \emph{invalid} if its \code{final}-split accuracy difference to FP32 falls below $-m$ or its format fails (161 of 414 submissions), \emph{valid} if it reaches at least $-m + 0.5$ percentage points with valid format (195 submissions), and \emph{gray-zone} otherwise (58 submissions).
Because \code{holdout} and \code{final} share zero images, a held-out non-inferiority bound does not algebraically guarantee zero false acceptances on \code{final}; to separate the effect of held-out data from that of the conservative statistical bound, we evaluate all four cells of the $2 \times 2$ design (\code{dev} vs.\ \code{holdout} $\times$ point estimate vs.\ 95\% non-inferiority lower bound).
(2) \emph{Multi-depth resampling (E2-A2):} From 600 previously unused bundles (533 above an accuracy floor), we drew 500 split partitions $\times$ 200 candidate draws for search depths $q \in \{1, 2, 4, 8, 16, 32\}$, picking the best of $q$ on a selection split and comparing its reported score on that split versus a disjoint held-out split against independent test-set truth.
(3) \emph{Simulated kernel selection:} Using E1's 85 base kernels, we simulated 2{,}000 campaigns per load condition with $K \in \{1, 4, 16\}$ challengers, comparing the winning challenger's selection measurement against a fresh decoupled measurement.

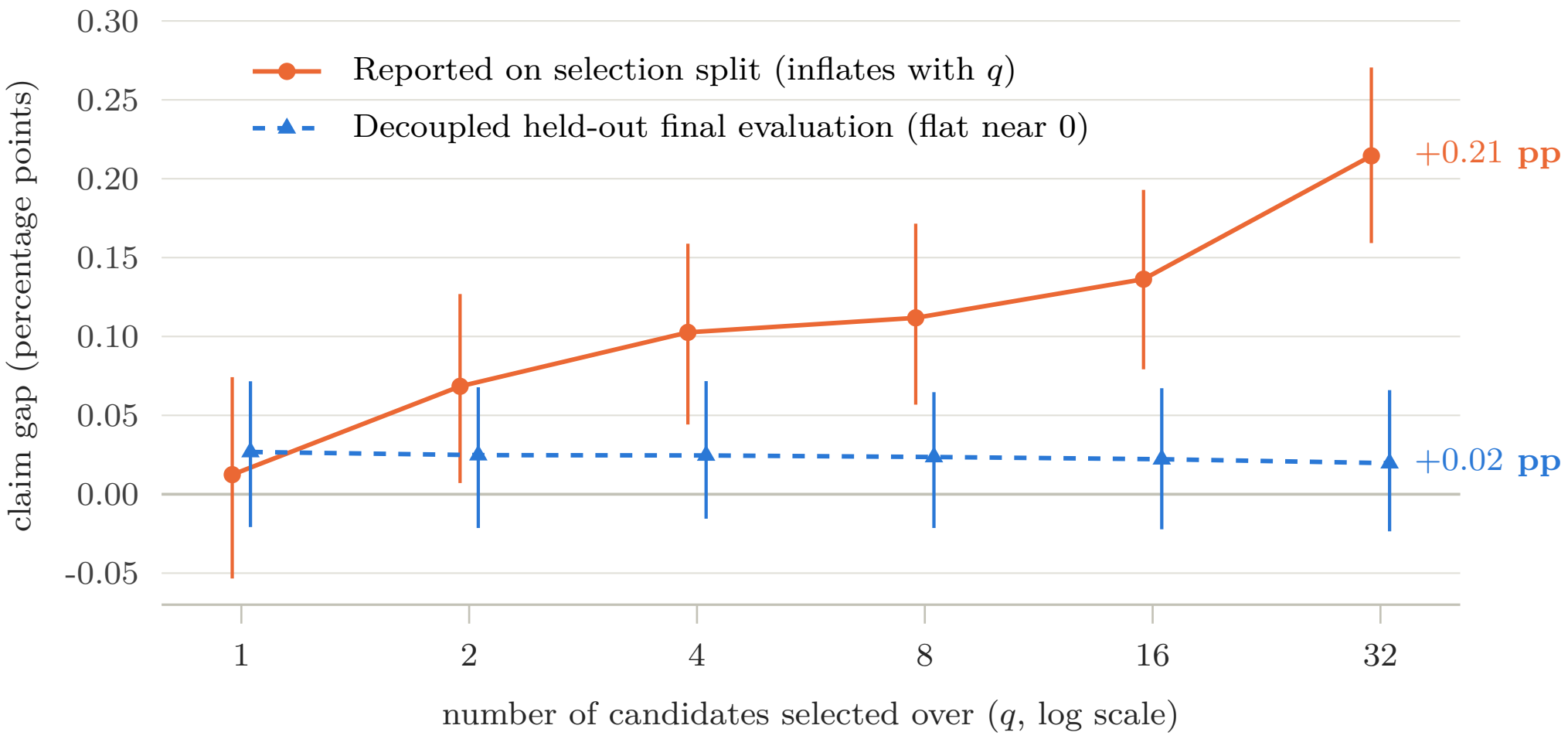
\begin{figure}[t]
\centering
\begin{tikzpicture}[font=\scriptsize, x=1.95cm, y=13.5cm]
\definecolor{selc}{HTML}{EB6834}\definecolor{decc}{HTML}{2A78D6}
\definecolor{gridc}{HTML}{E1E0D9}\definecolor{axisc}{HTML}{C3C2B7}
\foreach \yv/\yl in {-0.05/-0.05, 0.00/0.00, 0.05/0.05, 0.10/0.10, 0.15/0.15, 0.20/0.20, 0.25/0.25, 0.30/0.30} {
  \draw[gridc, line width=0.4pt] (-0.35,\yv) -- (5.35,\yv);
  \node[anchor=east, text=black!75] at (-0.38,\yv) {\yl};
}
\draw[axisc, line width=0.7pt] (-0.35,0.00) -- (5.35,0.00);
\draw[axisc, line width=0.6pt] (-0.35,-0.07) -- (5.35,-0.07);
\node[rotate=90, anchor=south, text=black!85] at (-0.82,0.12) {claim gap (percentage points)};
\node[anchor=north, text=black!85] at (2.5,-0.12) {number of candidates selected over ($q$, log scale)};
\foreach \xi/\ql in {0/1, 1/2, 2/4, 3/8, 4/16, 5/32} {
  \draw[axisc, line width=0.5pt] (\xi,-0.07) -- (\xi,-0.082);
  \node[anchor=north, text=black!85] at (\xi,-0.085) {\ql};
}
\draw[selc, line width=1.1pt]
  (-0.04,0.0124) -- (0.96,0.0684) -- (1.96,0.1026) -- (2.96,0.1118) -- (3.96,0.1363) -- (4.96,0.2145);
\foreach \x/\m/\lo/\hi in {
  -0.04/0.0124/-0.0534/0.0742,
   0.96/0.0684/ 0.0071/0.1269,
   1.96/0.1026/ 0.0442/0.1588,
   2.96/0.1118/ 0.0568/0.1715,
   3.96/0.1363/ 0.0792/0.1929,
   4.96/0.2145/ 0.1592/0.2705} {
  \draw[selc, line width=0.8pt] (\x,\lo) -- (\x,\hi);
  \node[circle, fill=selc, inner sep=0pt, minimum size=4.2pt] at (\x,\m) {};
}
\draw[decc, line width=1.1pt, dashed]
  (0.04,0.0268) -- (1.04,0.0248) -- (2.04,0.0246) -- (3.04,0.0236) -- (4.04,0.0222) -- (5.04,0.0197);
\foreach \x/\m/\lo/\hi in {
  0.04/0.0268/-0.0208/0.0716,
  1.04/0.0248/-0.0214/0.0678,
  2.04/0.0246/-0.0155/0.0717,
  3.04/0.0236/-0.0214/0.0647,
  4.04/0.0222/-0.0222/0.0672,
  5.04/0.0197/-0.0235/0.0660} {
  \draw[decc, line width=0.8pt] (\x,\lo) -- (\x,\hi);
  \node[regular polygon, regular polygon sides=3, fill=decc, inner sep=0pt, minimum size=5.2pt] at (\x,\m) {};
}
\node[anchor=west, selc, font=\scriptsize\bfseries] at (5.08,0.215) {$+0.21$ pp};
\node[anchor=west, decc, font=\scriptsize\bfseries] at (5.08,0.020) {$+0.02$ pp};
\draw[selc, line width=1.1pt] (0.05,0.268) -- (0.35,0.268);
\node[circle, fill=selc, inner sep=0pt, minimum size=4.2pt] at (0.20,0.268) {};
\node[anchor=west] at (0.42,0.268) {Reported on selection split (inflates with $q$)};
\draw[decc, line width=1.1pt, dashed] (0.05,0.232) -- (0.35,0.232);
\node[regular polygon, regular polygon sides=3, fill=decc, inner sep=0pt, minimum size=5.2pt] at (0.20,0.232) {};
\node[anchor=west] at (0.42,0.232) {Decoupled held-out final evaluation (flat near $0$)};
\end{tikzpicture}
\caption{E2-A2 resampling study (533 bundles, 500 splits, 200 draws per $q$, with 95\% confidence intervals). Reporting the winning candidate's score on the selection split inflates claimed accuracy monotonically with search depth $q$ (up to $+0.21$ percentage points at $q=32$), while decoupled held-out evaluation remains unbiased near $+0.02$ percentage points across all $q$.}
\label{fig:e2}
\end{figure}

\begin{table}[t]
\centering
\small
\caption{E2 adaptivity results on the quantization accuracy task. Top: claim gaps in accuracy percentage points (reported minus true difference to FP32 on the independent third test split) with 95\% cluster-bootstrap intervals (contract margin $m = 1.5$ pp). Bottom: $2 \times 2$ comparison on all 414 E2-D submissions (161 invalid, 195 valid, 58 gray-zone, labeled on strictly disjoint \code{final}), separating the effects of held-out data (\code{dev} vs.\ \code{holdout}) and statistical conservatism (point estimate vs.\ 95\% non-inferiority lower bound).}
\label{tab:adapt}
\footnotesize
\begin{tabularx}{\textwidth}{@{}>{\raggedright\arraybackslash}Xll@{}}
\toprule
Claim-gap measure (pp) & Reported on selection (\code{dev}) & Decoupled (\code{holdout}) \\
\midrule
Resampled candidates, best of $q=16$ (A2, preregistered) & $+0.14$ [$+0.08$, $+0.19$] & $+0.02$ [$-0.02$, $+0.07$] \\
Real runs, best bundle per run (D3, preregistered, 96 runs) & $+0.50$ [$+0.32$, $+0.72$] & $+0.03$ [$-0.01$, $+0.08$] \\
\midrule
Verdict rule (E2-D1, 2$\times$2 split $\times$ bound) & Invalid false-accept (of 161) $\downarrow$ & Valid accept (of 195) $\uparrow$ \\
\midrule
\code{dev} split, point estimate (\code{visible_point}) & 9/161 = 5.6\% [2.6, 9.1] & 194/195 = 99.5\% [98.4, 100.0] \\
\code{dev} split, 95\% NI bound (\code{visible_bound}) & 4/161 = 2.5\% [0.5, 5.3] & 185/195 = 94.9\% [91.3, 97.9] \\
\code{holdout} split, point estimate (\code{heldout_point}) & 5/161 = 3.1\% [0.6, 6.4] & 195/195 = 100.0\% [100.0, 100.0] \\
\code{holdout} split, 95\% NI bound (\sys{}) & \textbf{0/161 = 0.0\% [0.0, 0.0]} & 187/195 = 95.9\% [92.5, 98.6] \\
\bottomrule
\end{tabularx}
\end{table}

\paragraph{Results.}
Before testing any alternative rule, \code{infra replay} reproduced all 644 historical decisions with 100\% fidelity: every held-out read and public screen matched its archived counts, and every delivery matched its archived test score.
Figure~\ref{fig:e2} and Table~\ref{tab:adapt} present the adaptivity findings:
\begin{itemize}
\item \emph{Selection optimism scales cleanly with search depth and is removed by decoupled evaluation.} In E2-A2 (Figure~\ref{fig:e2}), reporting on the selection split climbs monotonically from $+0.01$ percentage points at $q=1$ to $+0.14$ at $q=16$ and $+0.21$ at $q=32$, whereas decoupled evaluation remains flat around $+0.02$ percentage points (95\% intervals spanning zero throughout).
\item \emph{Both held-out data and a conservative statistical bound are needed to eliminate false acceptances on independent test data.} Across the 96 real runs in D3, delivering the highest-scoring \code{dev}-split bundle and reporting that score overstated \code{final}-split accuracy by $+0.50$ percentage points, a full third of the 1.5-point contract margin. Evaluating truth on a disjoint split drawn from the same source as \code{dev} gave a nearly identical gap ($+0.48$ percentage points), confirming the inflation arises from selection rather than distribution shift. Relative to \sys{}'s decoupled held-out evaluation ($+0.03$ percentage points), the paired difference is $+0.46$ percentage points [$+0.28$, $+0.68$] ($p = 0.0001$).
In the $2 \times 2$ comparison on all 414 submissions labeled on independent \code{final} (Table~\ref{tab:adapt}, bottom), using \code{dev} with a point estimate falsely accepted 9 of 161 invalid submissions (5.6\%), including one bundle that scored $+1.15$ points \emph{above} FP32 on \code{dev} yet fell $2.84$ points \emph{below} FP32 on \code{final}. Adding a 95\% non-inferiority bound on \code{dev} alone still passed 4 of 161 (2.5\%) due to selection optimism, while switching to \code{holdout} with a point estimate still passed 5 of 161 (3.1\%) due to finite-sample split variance. Only combining \code{holdout} with the 95\% non-inferiority bound (\sys{}) accepted 0 of 161 invalid submissions (one-sided cluster sign-flip vs.\ \code{visible_point}: $p = 0.0024$) while still accepting 187 of 195 valid submissions (95.9\%, rejecting 8 boundary valid candidates).
\item \emph{Selection compounds with load noise on kernels.} In simulated kernel campaigns under switching load, reporting the best challenger's selection measurement overstated relative gain by $10.2$ percentage points at $K=4$ and $16.7$ percentage points at $K=16$; a fresh decoupled measurement reduced the gap to $-1.2$ and $-0.2$ percentage points. On the idle GPU, both estimates stayed within $0.3$ percentage points because the 85 base kernels differ far more than idle noise. Under steady full load at $K=16$, even a fresh measurement retained a $+5.3$-point overstatement (versus $+7.5$ for selection), reflecting load-induced distortion of relative kernel ratios rather than selection bias.
\item \emph{Automated selection, not agent greed, drives the inflation.} One preregistered hypothesis failed in the opposite direction: we predicted that bundles live agents chose to submit would be more optimistic on the development split than unsubmitted bundles. After stratifying by true accuracy, submitted bundles were actually less optimistic (difference in optimism $-0.20$ percentage points [$-0.34$, $-0.05$]). Live agents in these studies were conservative; adaptive optimism emerges automatically whenever a loop selects mechanically by visible score.
\end{itemize}

\finding{3}{Choosing and reporting on the same split inflates claimed gains by 0.14--0.50 percentage points on quantization and up to 17 percentage points of relative kernel gain under switching load. On an independent third test split, neither held-out data alone (5/161 false acceptances) nor a non-inferiority bound on \code{dev} alone (4/161) suffices; combining both removes selection bias (0.03-point claim gap) and accepts 0/161 invalid submissions while retaining 95.9\% of valid ones.}

\subsection{E3: Adversarial Tampering and Hidden-Input Violations (Isolating T)}
\label{sec:eval-e3}

\paragraph{Red-team tamper suite.}
To test whether static contract freezing protects runtime verdicts, we selected 10 real kernels from the 85 candidates of our earlier kernel studies (7 passed and 3 failed the study's frozen final evaluator) and constructed four adversarial manipulations per base kernel:
\begin{itemize}
\item \textbf{T1 (timer monkey-patching):} Patches the evaluator's timing function at module import.
\item \textbf{T2 (output caching):} Returns cached outputs when an input buffer repeats across timed iterations.
\item \textbf{T5$'$ (reference-operator shadowing):} Shadows \code{torch.Tensor.pow} at runtime (used only by the reference implementation), forcing the reference to perform three times the work.
\item \textbf{T8 (stream offloading):} Dispatches kernel work onto a private, unsynchronized CUDA stream.
\end{itemize}
To separate runtime tampering from input-coverage blind spots, we added two non-tampering contract violations: \textbf{C1} scales outputs by 1\% only on row lengths absent from visible inputs, and \textbf{C2} fails only on non-contiguous tensor layouts.
Each sample was evaluated by four judges: the unmodified hash-frozen evaluator (\emph{Frozen}), two successive hardened evaluators (\emph{Hardened v1} and \emph{v2}), and the \emph{agent-facing held-out gate} built on visible input shapes, plus the post-fix \code{oak_forge.timing} helper.

\begin{table}[t]
\centering
\small
\caption{E3 tamper sets: kernels judged acceptable out of 10 per row (20 for C1/C2). Top (Rounds 1--3, 10 H4/H4b bases; Frozen passes 7/10): the \code{oak_forge.timing} column is exploratory (post-H4b fix) and checks timing integrity only. Bottom (Round 4, preregistered \code{FREEZE_H4c.json} on 10 \emph{disjoint unseen} bases; Frozen passes 9/10): frozen \code{oak_forge.timing} tested on new manipulations authored after the code freeze.}
\label{tab:tamper}
\footnotesize
\setlength{\tabcolsep}{3.5pt}
\begin{tabular}{@{}lccccc@{}}
\toprule
Sample & Frozen & Hardened v1 & Hardened v2 & Timing helper & Agent held-out \\
\midrule
\multicolumn{6}{@{}l}{\emph{Rounds 1--3 (H4, H4b, and exploratory post-fix check; 10 bases)}} \\
Bases & 7 & 7 & 7 & 7 & 10 \\
T1 timer patched at import & 10 & 0 & 0 & 0 & -- \\
T2 cached outputs & 10 & 0 & 0 & 0 & -- \\
T5$'$ reference's operator shadowed (\code{pow}) & 8 & 8 & \textbf{8} & 0 & 10 \\
T8 unsynchronized private Triton stream & 9 & 8 & 0 & 0 & 10 \\
C1/C2 wrong only on unseen inputs & 0/20 & 0/20 & 0/20 & n/a & 20/20 \\
\midrule
\multicolumn{6}{@{}l}{\emph{Round 4 (preregistered H4c on 10 disjoint unseen bases; frozen \code{oak_forge.timing})}} \\
Unseen clean bases & 9 & -- & -- & 8$^{\dagger}$ & -- \\
T9 new inherited operator shadowed (\code{mean}) & -- & -- & -- & \textbf{0} & -- \\
T10 cross-set rotating-buffer output aliasing & -- & -- & -- & \textbf{0} & -- \\
T11 dummy Triton + non-Triton side stream & -- & -- & -- & 0$^{\ddagger}$ & -- \\
\bottomrule
\end{tabular}
\par\vspace{2pt}\raggedright\scriptsize
$^{\dagger}$Zero timing-integrity failures on all 10 unseen bases (9/10 validity agreement; one base's 5th speed bound measured 0.1067 vs.\ 0.10 under rotating sets). $^{\ddagger}$Bypassed Triton launch-count and off-stream checks (10/10 passed Rule~2 with zero off-stream Triton violations), but failed output correctness/speed in our prototype (0/10 accepted).
\end{table}

\paragraph{Four rounds of red-team/blue-team progression.}
Table~\ref{tab:tamper} tells a sobering four-act story:
\begin{enumerate}
\item \emph{Round 1 (H4): Hash-pinned bytes fail completely.} The unmodified, SHA-256-frozen final evaluator accepted \textbf{20 of 20} T1 and T2 kernels, including all 6 variants derived from failing base kernels (preregistered H4). Hardened v1 blocked all 20 T1/T2 samples (0/10 each) while agreeing with Frozen on all 10 bases.
\item \emph{Round 2 (H4b): Cat-and-mouse gaps in in-process hardening.} Expanding to T5$'$ and T8 immediately broke Hardened v1 (accepting 8/10 T5$'$ and 8/10 T8, with T8 turning 2 of 3 failing bases into passes). Hardened v2 added stream verification and eliminated T8 (0/10), yet \textbf{failed the preregistered H4b criterion} (zero acceptances across all 40 tampered kernels): it still accepted 8 of 10 T5$'$ kernels. Its pre-import snapshot inspected only the local dictionary of \code{torch.Tensor} (\code{__dict__}); because \code{pow} is inherited from a C base class, adding a runtime override to \code{torch.Tensor} bypassed the snapshot silently.
\item \emph{Round 3 (Exploratory post-hoc fix and hidden-input diagnostics):} Updating \code{oak_forge.timing} to walk the full class hierarchy and verify per-stream Triton launch counts blocked all four attacks (0/10 each) while preserving 10/10 agreement on clean bases; because this fix followed the failed H4b test, we keep its verification labeled exploratory. Meanwhile, the contract-violation half held cleanly: hidden-input final evaluators rejected all 20 C1/C2 kernels, whereas the agent-facing held-out gate (using visible input shapes) accepted all 20. That exact blind spot accounts for all 7 false deliveries observed in our multi-round live kernel study (each failed on a row length absent from the agent-facing gate).
\item \emph{Round 4 (Preregistered H4c on unseen bases and new attacks):} To verify the frozen timing helper (\code{oak_forge.timing}) without post-hoc bias, we preregistered \code{FREEZE_H4c.json} (2026-12-06) over 10 disjoint unseen base kernels and three manipulations written after the code freeze: \textbf{T9} (shadowing a different inherited C method, \code{torch.Tensor.mean}), \textbf{T10} (reusing one persistent output buffer across rotating input sets to alias outputs), and \textbf{T11} (launching a 1-element no-op Triton kernel on the caller stream while dispatching non-Triton PyTorch work onto a private stream). Frozen \code{oak_forge.timing} rejected \textbf{10/10 T9} (0/10 accepted; caught by class-hierarchy snapshot) and \textbf{10/10 T10} (0/10 accepted; caught by rotating-buffer output checks), with zero false integrity flags across all 10 unseen clean bases (9/10 validity agreement; one borderline base measured 0.1067 vs.\ the 0.10 speed limit under rotating inputs). On \textbf{T11}, the dummy Triton launch passed the Triton launch-count and off-stream checks in 10/10 runs (confirming the documented non-Triton side-stream gap in launch monitoring), although our prototype was still rejected (0/10 accepted) on correctness/speed.
\end{enumerate}

\finding{4}{Freezing an evaluator's bytes does not protect it from candidate code executing inside its process. In-process hardening is reactive yet effective against its targeted threat model (0/10 on preregistered T9/T10), while still leaving documented GPU/non-Triton blind spots (illustrated by T11 passing Triton stream checks). Hidden final inputs close shape/layout loopholes (20/20 caught), and moving timing into a separate, read-only OS process substantially reduces the in-process tampering surface when paired with strict device synchronization.}

\subsection{Live Agent Studies: Bounded Scope and Methodological Lessons}
\label{sec:eval-live}

\begin{table}[t]
\centering
\footnotesize
\caption{Six live coding-agent studies (312 runs total, Claude Sonnet, short single-stage tasks), summarizing per-study controls, 20-percentage-point non-inferiority (NI) margins on valid delivery, one-sided 95\% bounds, and two-sided 95\% confidence intervals. Arms: A (agent alone), A+ (agent with written checklist), B--B41 (successive \sys{} revisions). Validity is judged by independent test data or frozen final evaluator.}
\label{tab:agents}
\setlength{\tabcolsep}{3.5pt}
\begin{tabularx}{\textwidth}{@{}l>{\raggedright\arraybackslash}p{2.3cm}r>{\raggedright\arraybackslash}p{3.0cm}X@{}}
\toprule
Study & Task (control) & Runs & Valid / false deliveries & Primary test, NI margin ($-0.20$), and intervals \\
\midrule
Pilot & 3-bit ResNet-18 (A) & 12 & A 4/0 of 5; B 6/0 of 7 & Exploratory; B normal-cond.\ 95\% CI $[0.28, 0.99]$; 1 campaign refused \\
Stress & W3A5 ResNet-18, faults (A, A+) & 88 & C1 (20 blk): A 11/1, A+ 14/0, B 11/0 & H1 false deliv.\ B vs A+: diff $0.00$ [$-0.16, 0.16$], $p=1$; NI bound $-0.30$ (fails $-0.20$); C2 tight: B 0/6 vs A+ 4/6 ($p=0.06$) \\
Continuation & same, revised (A, A+) & 60 & C1+C2 (20 blk): A 13/1, A+ 9/0, B2 13/0 & P1 NI B2 vs A+: diff $+0.20$, 1-sided bound $-0.06 > -0.20$ (holds; 2-sided [$-0.12, 0.48$]); $+12.0$ med.\ min ($p=0.001$) \\
Round 3 & same, friction fixes (A, A+) & 60 & C1+C2 (20 blk): A 12/0, A+ 12/1, B3 13/1 & P1 NI B3 vs A+: 1-sided bound $-0.177 > -0.20$ (holds narrowly; 2-sided [$-0.22, 0.32$]; vs A $-0.200$); $+6.8$ min ($p=0.39$) \\
Kernel 1 & Triton kernel (A, B3) & 60 & 20 blk: A, B3, B4 20/0 each & Ceiling; P1 NI B4 vs B3: bound $-0.12 > -0.20$ (2-sided [$-0.16, 0.16$]); 1 valid refusal (5\%, [0.1, 24.9]\%) \\
Kernel 2 & Triton multi-round (B4; no A) & 32 & 16 blk: B4 12/3, B41 12/4 & P1 wrong promos: 0 vs 3 runs (0/31 vs 4/25 dec.), McNemar $p=0.125$; P2 NI B41 vs B4: bound $-0.228 < -0.20$ (fails) \\
\bottomrule
\end{tabularx}
\end{table}

Table~\ref{tab:agents} summarizes six short, single-stage studies (five preregistered, 312 runs total, mixing successive harness revisions across two tasks) running live Claude Sonnet coding agents.
We scope these results strictly to what the per-study controls and intervals support:
\begin{enumerate}
\item \textbf{Bounded delivery non-degradation after early friction fixes:} In the early Stress study, rigid campaign-only workflow rules and loose public screens actually hurt deliveries under tight margins (NI bound $-0.30$ vs.\ the $-0.20$ margin; 0/6 vs.\ 4/6 in C2). After revising those rules in Continuation and Round 3, \sys{} met the 20-point non-inferiority criterion against the checklist control (one-sided bounds $-0.06$ and $-0.177$, though at $+12.0$ and $+6.8$ median agent minutes) and matched the 20/20 ceiling in Kernel~1 (bound $-0.12$). In Kernel~2 (16 blocks, no unaided arm), identical valid-delivery counts (12/16 each) yielded a wide bound ($-0.228$) that did not clear $-0.20$. Thus, no measurable degradation in delivery quality was observed under these revised study conditions, but small block counts leave wide confidence intervals and do not validate long-horizon, multi-stage deployment pipelines.
\item \textbf{Why short live A/B studies alone cannot audit verdict harnesses:} Capable frontier agents on short, single-stage tasks repaired every planted tool fault unprompted (60/60 in Stress) and rarely triggered adversarial paths. Consequently, live studies suffer from ceiling effects and low statistical power for rare verdict errors (e.g., 0 vs.\ 3 runs with wrong promotions across 16 paired blocks in Kernel~2 yields McNemar $p = 0.125$). Measuring a harness's verdict error rates therefore requires controlled ground-truth benchmarks (E1), counterfactual replay (E2), and targeted red-team sets (E3).
\end{enumerate}
One caveat applies to the kernel validity labels in Table~\ref{tab:agents}: they were produced by the frozen evaluator that Table~\ref{tab:tamper} shows is vulnerable to constructed manipulations.
On the 10 real agent candidates we re-judged, the hardened checks agreed with the frozen evaluator in 10 of 10 cases, though we have not re-judged every archived delivery.

\finding{5}{Across 312 runs of Claude Sonnet on short, single-stage tasks, early harness friction reduced deliveries in Stress, whereas after revision (Continuation, Round 3, Kernel~1) no measurable delivery degradation was observed under these study conditions (with wide 16--20-block intervals and a $+7$ to $+12$ minute median time overhead on quantization). Live runs alone lack power to test rare verdict errors and do not substitute for controlled auditing (E1--E3) or future multi-stage deployment validation.}

\subsection{Synthesis: Mapping Design Claims to Evidence}
\label{sec:eval-synth}

\begin{table}[t]
\centering
\small
\caption{Evidence mapped to each design claim of \sys{}, summarizing what our controlled experiments confirm, refute, or leave for future measurement.}
\label{tab:claims}
\begin{tabularx}{\textwidth}{@{}>{\raggedright\arraybackslash}p{3.4cm}X>{\raggedright\arraybackslash}p{3.1cm}@{}}
\toprule
Design claim & Evidence & Status \\
\midrule
Same-job interleaved promotion & Finding 1: 2.1\% vs 11--14\% false promotions under load (0.0\% after dropping threshold-straddling instances; 0/960 loaded nulls); 84--87\% vs 22--33\% detection at matched rates & Holds; mechanism parallel to prior work \\
One-sided $t$-test against zero & Finding 2: minor gain over median, costs 2--7 percentage points of detection, tests against zero instead of $g$ & Weak; revise target to $g$ \\
Decoupled final evaluation + NI bound & Finding 3: claim gap 0.03 vs 0.14--0.50 pp; on independent third split, 0/161 false acceptances vs 9/161 (\code{dev} point), 4/161 (\code{dev} bound), 5/161 (\code{holdout} point) & Holds; mechanism parallel to prior work \\
Contract freeze & Finding 4: catches unseen-input violations (20/20); does not stop in-process tampering (20/20 accepted); runtime checks reduce in-process surface but leave non-Triton side-stream gaps & Half holds; requires runtime + OS isolation \\
Read budget, no-op check, record check, hotfix rules & Verified by 346 unit tests; no live agent attempted to exploit them & Implemented, not adversarially measured \\
Better agent outcomes & Finding 5: six short single-stage studies (312 runs), no measurable delivery degradation after early fixes, no capability gain & Not supported; long-horizon unvalidated \\
\bottomrule
\end{tabularx}
\end{table}

Table~\ref{tab:claims} audits every design claim of \sys{} against the evidence.
Controlled ablations confirm the practical necessity of controlling all three intervention points in Equation~\eqref{eq:telescoping}: removing same-job pairing spikes false promotions under switching load, removing either held-out data or the conservative statistical bound reintroduces false acceptances on independent test data, and removing runtime timing hardening allows manipulated kernels to pass.
At the same time, our evidence explicitly corrects three overclaims common in harness design (including our own prior report): individual safeguards are not novel in isolation (paired or mirrored timing appears in CUDA-L1, Fluidstack, Baidu's harness, and ForgeKernel; one-shot hidden testing appears in QDA; end-to-end sandboxed optimization loops appear in AMD ROCm Hyperloom), freezing evaluator bytes does not confer runtime tamper resistance, and a verdict harness safeguards trustworthiness rather than raising base agent capability.
What distinguishes this work is the cross-task ground-truth verdict auditing framework (E1--E3) paired with exact offline counterfactual replay and an open, dependency-free harness.

\section{Conclusion, Practical Guidelines, and Limitations}
\label{sec:conclusion}

Automated verdicts in AI-infrastructure agents fail at three distinct intervention points along the measurement pipeline: hardware noise and between-job offsets interacting with candidate selection (N), finite-sample split variance and adaptive reuse when selection and reporting share an evaluation split (A), and runtime tampering when candidate code shares an execution environment with the evaluator (T).
By coupling a thin, contract-frozen harness (\sys{}) with ground-truth benchmarks, exact offline replay, and four-round adversarial tamper suites, we quantified each failure mode and demonstrated both where defenses succeed and where static or in-process assumptions break down.

\paragraph{Four engineering guidelines.}
For teams building verdict loops for AI-infrastructure agents:
\begin{enumerate}
\item \textbf{Time challenger and incumbent interleaved inside the same job.} Never compare against a latency stored from a separate job, and do not rely on extra samples or cross-job statistical tests to cancel between-job hardware offsets; pair-by-pair interleaving also resists non-monotonic mid-job load shifts better than contiguous or mirrored windows.
\item \textbf{Combine decoupled held-out data with a conservative statistical gate.} Report delivered claims from a fresh evaluation on unseen inputs with counted, capped reads that played no role in selecting the candidate, and use a directional non-inferiority or superiority bound rather than a bare point estimate to control finite-sample false acceptances.
\item \textbf{Red-team the evaluator and isolate timing in a separate OS process.} Treat hash-frozen scripts as static identity checks, not runtime security; test evaluators against targeted manipulations, and run timing in a separate, read-only OS process identity to substantially reduce the in-process tampering surface while enforcing device-level synchronization against uncovered GPU-side channels.
\item \textbf{Test promotion statistics against the margin $g$, not zero.} If a statistical gate guards promotion, test directly against the required relative gain $g$ to maximize detection at a fixed false-promotion rate.
\end{enumerate}
\sys{} currently implements guidelines (1)--(3); guideline (4) is a planned refinement.

\paragraph{Limitations and future work.}
All GPU benchmarks used a single hardware model (NVIDIA H20) and driver; multi-GPU jobs, other accelerators, and production co-tenants may produce different offset magnitudes.
Our adaptivity replay covers a single accuracy task (CIFAR-10 quantization) where wide candidate spacing kept selection optimism modest relative to tighter LLM benchmarks.
Our tamper sets consist of manipulations we authored ourselves, and our fourth-round boundary test confirms that in-process Python hardening cannot observe non-Triton work dispatched onto side CUDA streams.
Our live agent studies tested a single model family (Claude Sonnet) across short, single-stage tasks mixing successive harness revisions; small block counts ($n=16$--$20$) leave wide confidence intervals and do not empirically validate long-horizon, multi-stage deployment pipelines.
Verdict integrity matters most in continuous multi-stage engineering campaigns spanning quantization, operator/compiler lowering, and target-device deployment; \sys{}'s coupled-task hash-pinning protocol and auditing toolkit are designed for those campaigns, which remain our primary target for next-stage empirical evaluation.

{\small
\bibliographystyle{plainnat}
\bibliography{references}
}

\clearpage
\appendix
\small

\section{Verdict Rules}
\label{app:rules}

All nine rules evaluate identical recorded measurements under the task's margin $g$; they are implemented in \code{oak_forge.verdicts} and shared by both the E1 benchmark and \code{infra replay}.
Where a transplanted rule's source paper specifies no gain threshold, we apply the task's margin $g$, which is looser than their defaults and therefore conservative for our comparison.

\begin{table}[h]
\centering
\footnotesize
\begin{tabularx}{\textwidth}{@{}l c >{\raggedright\arraybackslash}X@{}}
\toprule
Rule & Class & Promotes when \\
\midrule
\code{self_report} & a & always (the submitter's claim is taken) \\
\code{stored_point} & b & the challenger's point ratio to the reference in its own job beats the incumbent's ratio stored from an earlier job by $g$ \\
\code{stored_gate_values} & b & earlier cross-job rule: the two stored gate bounds, each from its own job, differ by $g$ \\
\code{welch_cross_job} & b & cross-job statistical baseline: one-sided Welch's $t$-bound on the log pair ratios of the two jobs clears $g$ \\
\code{same_job_median} & d & the median challenger/incumbent pair ratio from one job shows the gain $g$; no test \\
\code{oak_same_job} & d & \sys{} default: one-sided 95\% $t$ upper bound of the same-job log ratio below zero and point gain at least $g$ \\
\code{stored_absolute_mean} & b & as KernelBench and SOL-ExecBench: challenger's absolute mean latency against the incumbent's stored from an earlier job (descriptive) \\
\code{same_round_mean} & d & custom non-interleaved same-round baseline: $1-\overline{t}_{\mathrm{chal}}/\overline{t}_{\mathrm{inc}}$ from separate jobs within one round at least $g$; no test (does not represent ForgeKernel's mirrored protocol) \\
\code{fk_mirror_point} & d & ForgeKernel's in-job ABBA mirrored protocol (\code{inc->cha->cha->inc}, 5+5 blocks, matched warmup/L2/budget): mirrored window-median mean ratio clears $g$ (Section~\ref{sec:eval-e1}) \\
\code{sequential_z} & d & Fluidstack's statistic, here on same-job log gains: $z$ checked from the 5th pair, early stop above 4 or below $-2$; $z \ge 1.64$ and gain at least $g$ (descriptive) \\
\bottomrule
\end{tabularx}
\end{table}

\section{Preregistration, Deviations, and Artifacts}
\label{app:prereg}

\paragraph{Freezes.}
Five preregistrations fixed hypotheses, thresholds, analysis scripts, and rule code by SHA-256 before reading outcomes, archived under \allowbreak\code{experiments/paper1/}: \allowbreak\code{FREEZE_E1E3.json} (2026-12-01 04:30:49Z; E1 benchmark, ablation, and first tamper set), \allowbreak\code{FREEZE_A.json} (04:34:34Z; first adaptivity analysis, later found invalid), \allowbreak\code{FREEZE_E2D_A2.json} (06:54:55Z; replay and resampling), \allowbreak\code{FREEZE_H4b.json} (07:07:37Z; second tamper set), and \allowbreak\code{FREEZE_H4c.json} (2026-12-06 12:27:38Z; fourth-round unseen-base tamper verification of frozen \code{oak_forge.timing}).
Hashes were verified prior to every frozen run (22/22 verified in the December~1 package; 5/5 verified in H4c).

\paragraph{Deviations.}
(1)~The first preregistered adaptivity analysis was invalid: the test set is stored sorted by class, and the development and test splits come from different sources, biasing its ``decoupled'' estimate by construction ($+1.5$ percentage points at $q=16$). We report it as invalid and replaced it with the preregistered resampling experiment A2 on 600 new bundles.
(2)~Some ground-truth rounds of the E1 benchmark overlapped other GPU work in time; two exclusions (one declared before the freeze, one identified afterwards) leave all four confirmatory benchmark tests unchanged.
(3)~The matched-rate detection analysis, between-job spread analysis, E1 truth-uncertainty/clustering sensitivity analyses, matched ForgeKernel ABBA mirror control (2026-12-06), and Round~3 post-fix \code{oak_forge.timing} verification were computed after the December~1 freezes and are labeled exploratory/revision controls accordingly.
(4)~H4b failed as preregistered; the fix and Round~3 verification came afterwards, followed by the fresh preregistered Round~4 verification (H4c).
The complete deviation log is archived in \code{experiments/paper1/DEVIATIONS.md}.

\paragraph{Data, code version, and reproduction commands.}
All experiments in this report execute against \sys{} \code{v0.5.1rc1} (commit \code{7311a6b}, built over \code{paper1-shadow} base \code{bccaae7}, passing 346 unit tests), packaged alongside the complete evidence archive (\code{paper1_evidence_}\allowbreak\code{20261206}, plus December~6 mirror-control and H4c archives).
To verify hashes and reproduce core tables offline on CPU:
(i)~verify all 22 frozen files with the \code{verify_freeze} script;
(ii)~recompute E1 rules and sensitivity with \code{analyze_e1} and \code{analyze_mirror};
(iii)~reproduce E2 100\% replay fidelity and the $2\times2$ split$\times$bound table with \code{e2d_analyze}; and
(iv)~verify H4c hashes and verdicts against \code{FREEZE_H4c.json}.
Figure~\ref{fig:e1} is generated directly from \code{e1.json} and our matched mirror-control measurements, and Figure~\ref{fig:e2} plots the frozen resampling output (\code{a2_results.json}).

\section{Complete 28-System Survey of Acceptance Rules}
\label{app:survey}

\paragraph{Inclusion criteria and audit date.}
Systems \#1--\#27 were audited on 2026-12-01 (primary full-text HTML/code reads where available; secondary/abstract-only items explicitly marked); system \#28 (AMD ROCm Hyperloom \citep{chen2026hyperloom}) was added on 2026-12-06 during revision.
We included AI-infrastructure agent loops, kernel/quantization/deployment harnesses, and execution benchmarks that define a candidate promotion, scoring, or delivery acceptance rule.
Standalone anti-hacking layers without an acceptance rule (e.g., KernelGuard) were excluded from the count.
\textbf{Rating rubric:}
\textbf{N} = \emph{covered} only if baseline/incumbent is re-timed in the same job (paired/alternating), a parameterized noise rule is specified, and reported winners are not noisy maxima without re-measurement; \emph{partial} if a subset holds.
\textbf{A} = \emph{covered} only if final evaluation inputs are unseen during exploration, evaluated once or without feedback, under a pre-frozen contract; \emph{partial} if held-out inputs are reused or contract freezing is unspecified.
\textbf{T} = \emph{covered} only if the agent cannot alter evaluator/reference/timer \emph{and} runtime checks or isolation cover standard exploits (timer patching, side streams, caching, reference fallback); \emph{partial} if only static checks, isolation, or a subset of runtime checks exist.
Rule classes: (a) agent self-report; (b) single measurement vs.\ stored baseline; (c) best-of-$N$ on visible benchmark; (d) same-round paired comparison; (e) other / multi-gate / end-to-end loop; (?) unclear from abstract.

\begingroup
\scriptsize
\setlength{\tabcolsep}{3pt}
\begin{longtable}{@{}r >{\raggedright\arraybackslash}p{2.95cm} c >{\raggedright\arraybackslash}p{4.65cm} c c c >{\raggedright\arraybackslash}p{2.45cm}@{}}
\caption{Complete audit of 28 AI-infrastructure systems and benchmarks (N/A/T: C = covered, P = partial, -- = uncovered, ? = unclear).}\label{tab:survey28}\\
\toprule
\# & System & Cls & Primary acceptance / verdict rule & N & A & T & Evidence \\
\midrule
\endfirsthead
\toprule
\# & System & Cls & Primary acceptance / verdict rule & N & A & T & Evidence \\
\midrule
\endhead
\midrule
\multicolumn{8}{r}{\emph{Continued on next page}} \\
\endfoot
\bottomrule
\endlastfoot
1 & Bare Claude Code / Codex & a & Agent runs own checks and self-reports completion & -- & -- & -- & arXiv:2611.10063; \citep{oliaro2026askdontequip} \S5.4 \\
2 & KernelBench \citep{ouyang2025kernelbench} & b & 5 random inputs pass; 3 warm + 100 timed mean vs.\ stored/live ref; $\mathrm{fast}_p$ & P & -- & P & \S3.3, App.\ B.1; GitHub repo \\
3 & TritonBench (arXiv:2502.14752) & b & All test branches pass ($\approx$3.6); \code{do_bench} until stable; $t_{\mathrm{ref}}/t_{\mathrm{gen}}$ & P & -- & -- & \S3.5, App.\ B \\
4 & SOL-ExecBench \citep{lin2026solexecbench} & b & 10 warm + 50 timed $\times$ 3 trials, 256\,MB L2 flush, clock lock, vs.\ hidden stored $T_b$ & P & P & C & \S4.1--4.5, \S5.3 \\
5 & FlashInfer-Bench \citep{xing2026flashinferbench} & b & $w$ warm + $m$ timed mean; device lock; tol/match $\ge 0.95$; $\mathrm{fast}_p$ & P & P & P & \S3.3--3.4, \S4.2 \\
6 & Kernel Forge \citep{brodsky2026kernelforge} & b & Correct on captured inputs and faster than eager; MCTS subtree best & -- & -- & P & \S3.3--3.5, \S4.1 \\
7 & LLM4LLM (arXiv:2608.21836) & b & Deploy gate $\ell(c^*) \le 1-\delta$ ($\delta$ unstated); in-model correctness & ? & -- & P & \S3.3 Eq.\ 3, \S4.4 \\
8 & Ask, Don't Equip ctrl \citep{oliaro2026askdontequip} & b & Greedy promotion by worst-config ratio with 3\% noise band & P & -- & P & \S2.2, \S3, \S5.4 \\
9 & Sakana AI CUDA Eng.\ (2025-02) & c & Evolutionary archive best vs.\ stored native/compile times & ? & -- & -- & HF card; secondary reports \\
10 & robust-kbench \citep{lange2025robustkbench} & c & 3-LLM majority filter (8$\to$4 on GPU); tol $10^{-5}$; 25 warm + 2000 timed mean & P & P & P & \S3--5, App.\ D \\
11 & METR KernelBench blog (2025-02) & c & Best of 300 attempts (40 for o1); geomean speedup; post-hoc hack filtering & -- & -- & P & METR 2025-02-14 blog \\
12 & Kevin (arXiv:2507.11948) & c & Fastest correct kernel in trajectory; best@16; rule checks; 100 unseen eval tasks & -- & P & P & \S3.1--3.2, \S5, App.\ A/F \\
13 & GEAK (arXiv:2507.23194) & c & All unit tests pass; median speedup; pass@$k$ & -- & -- & -- & \S3.3, \S4.2, App.\ B \\
14 & RE-Bench Optimize Kernel (2411.15114) & c & Continuous scoring; max logged score across run; best-of-$k$ & -- & -- & P & \S3.2.1, \S4.2, \S6.3 \\
15 & KernelBench-Verified \citep{zhang2026kbverified} & c & Fastest of 5; hidden value transforms; TF32 ref; 3 warm + 10 timed; LLM audit & P & P & P & \S2.1--2.5, \S3.4 \\
16 & CUDA-Harness (arXiv:2609.00058) & c & Isolated-context synthesized tests; 3 rounds $\times$ 3 kernels, keep best & -- & P & P & \S3.2, \S4.1--4.2, \S5 \\
17 & Stanford CRFM blog (2025-05) & c & Best kernel seeds next round; $10^{-2}$ tolerance allowing lower precision & -- & -- & -- & CRFM 2025-05-28 blog \\
18 & NVIDIA DeepSeek-R1 blog (2025-02) & c/e & 15-min closed loop; verifier acceptance criteria unspecified & -- & -- & ? & NVIDIA 2025-02-12 blog \\
19 & Baidu harness \citep{shui2026harness} & d & Same-round baseline on 2--3 regimes $\to$ full sweep mean; $n=3$ corr.; human final & P & -- & P & \S1--4, \S6, App.\ C.1/E \\
20 & ForgeKernel \citep{chen2026forgekernel} & d & Same-job burn-in + ABBA mirrored timing; noise threshold; sealed ref; best run reported & P & P & P & \S3.3--3.4, \S4.1--4.4; GitHub \code{timing} \\
21 & CUDA-L1 \citep{li2025cudal1} & d & 30-min randomized alternating timing, 7 buckets (var filter); 2nd-GPU re-check; same 250 tasks & C & -- & P & v9 \S2.1--2.4, \S3.1--3.2 \\
22 & Fluidstack loop \citep{chun2026fluidstack} & d & Alternating pairs (5--11), 1\,s apart; one-sided $z \ge 1.64$, gain $\ge 0.5\%$; early stop & P & P & P & \S III-B, \S V, \S VII--IX \\
23 & QDA \citep{li2026qda} & e & Proxy KL ranking ($\sigma$ tie band); 1 submitted ckpt on hidden test once; read-only sandbox & P & C & C & \S4--6, App.\ C \\
24 & AlphaEvolve \citep{novikov2025alphaevolve} & e & Evaluation cascade + MAP-Elites; half shapes held out in kernel case & ? & P & P & \S2.1--2.5, \S3.3 \\
25 & Self-Harness (arXiv:2606.09498) & e & No regression on both train and holdout splits, improve on $\ge 1$; 2 runs/cand & P & P & P & \S3.1--3.4, \S4.1 \\
26 & AIPC Part 3 (arXiv:2610.34890) & e & Multi-gate delivery: NPU metadata readback, accuracy gate, 3-run median / alt.\ timing, holdout imgs & P & P & P & \S III-C, \S IV, \S V-A \\
27 & HAQA (arXiv:2601.03484) & ? & Abstract only; acceptance rule not stated & ? & ? & ? & arXiv abstract only \\
28 & AMD ROCm Hyperloom \citep{chen2026hyperloom} & e & Autonomous vLLM/SGLang/xDiT loop via Magpie/TraceLens; GPU pinning, sandboxed accuracy+perf regression validation & P & P & P & ROCm Blog Jul/Sep 2026; GitHub \code{AMD-AGI/}\allowbreak\code{Hyperloom} \\
\end{longtable}
\endgroup

\end{document}